\documentclass[10pt,twocolumn,letterpaper]{article}

\usepackage[pagenumbers]{cvpr} 

\definecolor{cvprblue}{rgb}{0.21,0.49,0.74}
\usepackage[pagebackref,breaklinks,colorlinks,allcolors=cvprblue]{hyperref}
\usepackage{multirow}
\usepackage{colortbl}  
\usepackage{circledsteps}
\definecolor{badge1}{HTML}{3FA36B}  
\definecolor{badge2}{HTML}{4569C4}
\definecolor{badge3}{HTML}{F5D76E}
\newcommand{\badge}[1]{\Circled[fill color=badge#1,outer color=badge#1,inner color=white]{#1}}
\usepackage{pifont}

\def\confName{CVPR}
\def\confYear{2027}

\newcommand{\danny}[1]{}
\usepackage[normalem]{ulem}  
\newcommand{\dannydel}[1]{}

\newcommand{\KGnote}[1]{}

\newcommand{\ourmethod}{\textsc{PAST-WM}}
\newcommand{\ourmethodspace}{\textsc{PAST-WM} }
\newcommand{\ourevaldataset}{\textsc{PROSE-B}ench}
\newcommand{\ourevaldatasetspace}{\textsc{PROSE-B}ench }

\title{Learning Persistent-State World Models from Video}

\author{%
  Danny Tran \hspace{.4in} Kristen Grauman \\ \\
    The University of Texas at Austin
}

\begin{document}
\maketitle

\begin{abstract}
World models enable planning by predicting action consequences. However, current models often perform their predictions in visual observation space---which is limited by partial observability, difficulty in specifying complex goals, and long-horizon uncertainty. This motivates learning compact, persistent world states that capture action consequences, even when subtle or no longer visually observable. We introduce Persistent Action-conditioned State Transitions for World Modeling (\ourmethod), a JEPA-based framework that jointly learns history-conditioned states and action-conditioned dynamics through predictive and rollout objectives that encourage retaining relevant action consequences. Contrastive language--state alignment provides semantic grounding, while a goal predictor enables language-guided planning in state space. Across diverse tasks and environments, we evaluate \ourmethodspace on two fundamental tasks: procedural planning to assess state-change reasoning and online mistake detection to assess deviations from expected states. To better evaluate reasoning about persistent action consequences, we further introduce \ourevaldataset, a new procedural planning benchmark. Together, our results demonstrate that tracking what actions change---and what persists---enables world models to reason beyond immediate visual observations. \footnote{Project page:~\url{https://vision.cs.utexas.edu/projects/PAST-WM/}.}

\begin{figure}[t]
    \centering
    \includegraphics[width=\columnwidth]{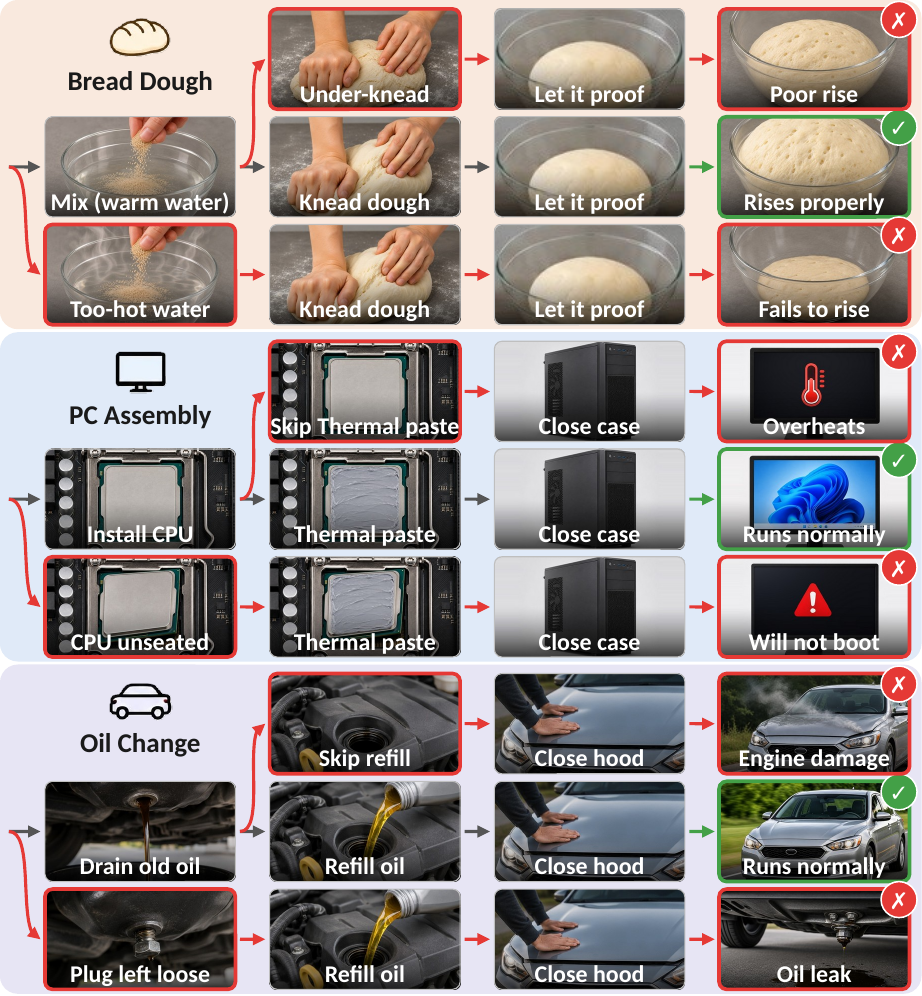}
    \caption{\textbf{Similar Observations, Different States.} For each task (baking bread, assembling a PC, and changing a car's oil), the middle row shows the correct sequence, while the upper and lower rows introduce mistakes. After subsequent steps (proofing the dough, closing the case, or closing the hood), correct and mistaken executions look nearly identical, yet produce different outcomes: dough that rises or stays dense, a computer that runs normally, overheats, or fails to boot, and an engine that runs normally, leaks oil, or suffers damage. This motivates learning persistent world states that retain action consequences beyond current observations. Our multi-step predictive supervision encourages states to preserve information about relevant interactions necessary to predict future outcomes, even when no longer visible.}
    \label{fig:intro}
    \vspace{-1.75em}
\end{figure}

\begin{figure*}[t]
    \centering
    \includegraphics[width=0.95\textwidth]{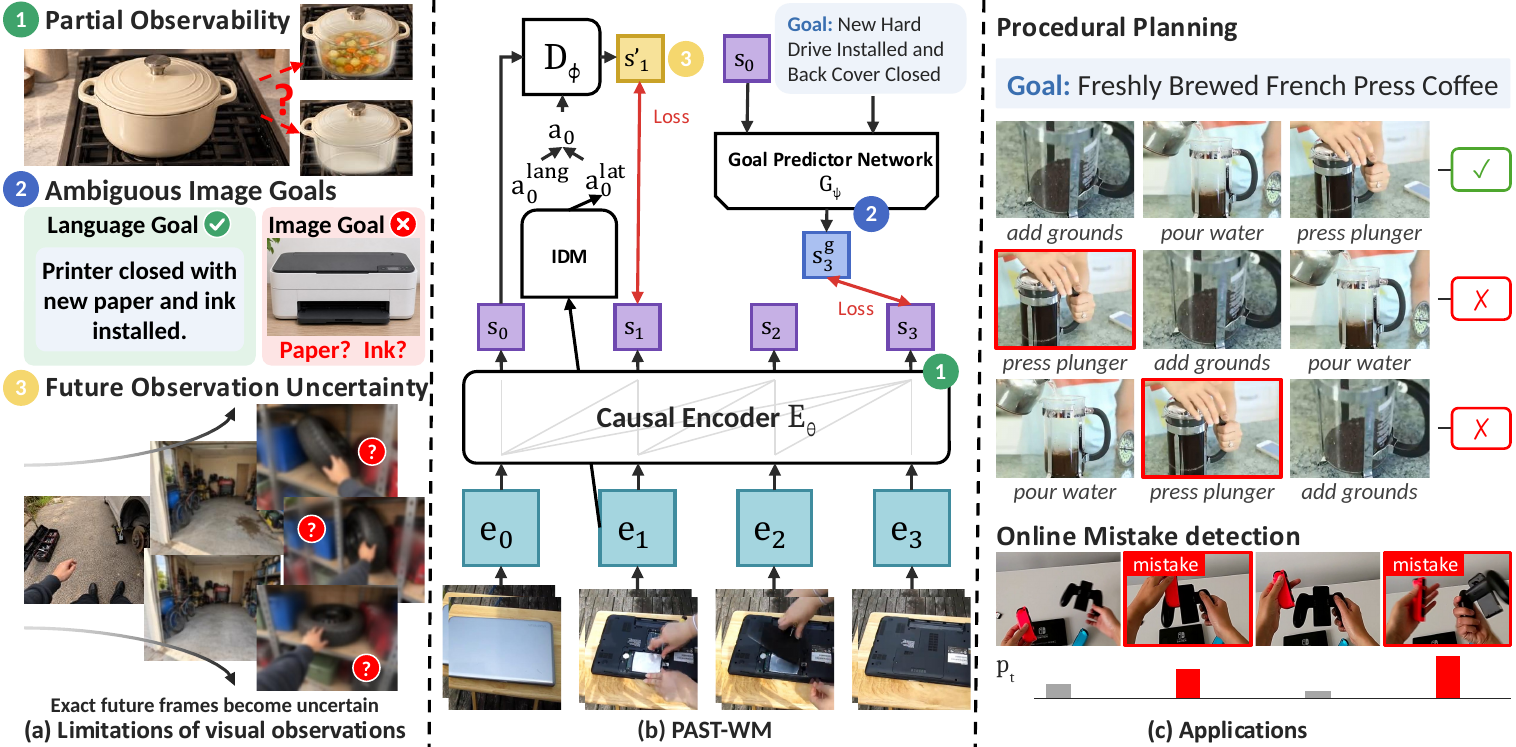}
    \caption{\textbf{Overview.} (a) Observation-based world models face three limitations: \badge{1} partial observability of the underlying world state, \badge{2} difficulty specifying complex goals as target images, and \badge{3} uncertainty over long horizons. (b) \ourmethodspace addresses these limitations by \badge{1} learning history-conditioned states that preserve past interaction consequences with predictive and contrastive objectives, \badge{2} grounding the learned state space in language, enabling language specified state goals, and \badge{3} learning dynamics in our learned state space as opposed to precise visual details. (c) The learned states support procedural planning through counterfactual action prediction and online mistake detection by identifying deviations from expected state changes.
    }    
    \label{fig:teaser}
    \vspace{-1.75em}
\end{figure*}

\end{abstract}

\section{Introduction}
\label{sec:intro}
Humans plan by imagining how the world unfolds under different actions to reach a goal. Consider baking bread: we activate yeast in warm water, mix the ingredients, knead the dough, and let it rise before baking. We can imagine alternative actions and their consequences: hot water could kill the yeast, while insufficient kneading prevents proper rising. Although appearing similar after mixing, our actions leave lasting changes that determine how it responds to subsequent steps. During proofing, one dough expands while another remains dense. Critically, reasoning about these possibilities requires more than predicting future observations; it requires understanding the underlying world state, how it has changed, and how different actions might transform it (see Fig.~\ref{fig:intro}).


Observation-space world models are a scalable way to learn real-world dynamics from abundant videos, using future observation prediction as a natural supervision signal~\citep{bar2025navigation, bai2026whole, agarwal2025cosmos, wan2025wan, hacohen2024ltx, pallotta2026egocontrol}. However, observation prediction has fundamental limitations (see Fig.~\ref{fig:teaser}a). Observations provide only a partial view of the world and similar observations may reflect different underlying states. Complex goals are also difficult to specify visually~\citep{tran2026egoexo, zhang2026h, bar2025navigation, bai2026whole}. For example, replacing a printer’s paper and ink and closing it cannot be specified by a single target image. Verification then requires external Vision-Language Models (VLMs)~\citep{chen2025planning, niu2024schema, chen2023llm, wang2026vagen} or intermediate visual goals that assume prior knowledge.
Furthermore, real-world uncertainty makes long-horizon observation prediction infeasible. Other work represents states and actions in language~\citep{chen2025planning, niu2024schema, chen2023llm, wang2026vagen}, but language may omit spatial relationships, perceptual details, physical properties, and fine-grained interactions. For example, dough's elasticity and gluten development are hard to describe precisely, as are the kneading force and motion. This can conflate distinct states and actions, impairing dynamics prediction.

These limitations motivate learning compact, visually grounded states that retain relevant action consequences and support goal-directed planning through state evolution rather than visual observations.
Supervising such states is challenging: models must identify which interactions affect future dynamics and retain their consequences even when they become unobservable.
World models that reason over such states could enable agents to better understand how the world has evolved and make decisions beyond current observations. In robotics, this could support long-horizon planning that accounts for completed actions and task dependencies, even when relevant objects leave view. In augmented reality, wearable AI assistants could track procedural progress and detect skipped prerequisites or incorrectly executed steps by reasoning over the underlying state.

Towards that end, we introduce \textbf{P}ersistent \textbf{A}ction-conditioned \textbf{S}tate \textbf{T}ransitions for \textbf{W}orld \textbf{M}odeling (\ourmethod), a JEPA-based framework~\citep{lecun2022path} for learning persistent, compact, visually and semantically grounded states (see Fig.~\ref{fig:teaser}b). We jointly learn history-conditioned states, inverse dynamics, and action-conditioned dynamics through predictive and rollout contrastive objectives. Long-horizon rollouts encourage states to retain relevant action consequences even when unobservable. For example, predicting whether dough will rise requires remembering how the yeast and dough were treated, even when their effects are no longer observable (see Fig.~\ref{fig:intro}). We fuse language actions with IDM-inferred latent actions, which capture fine-grained interactions. To plan, we learn a goal predictor mapping language goals into a state, while contrastive alignment encourages capturing goal-relevant semantics.

We evaluate our world model and learned states on six total datasets and two complementary tasks: procedural planning and online mistake detection (see Fig.~\ref{fig:teaser}c). For planning, we evaluate on WorldPrediction~\citep{chen2025worldprediction, tang2019coin, zhukov2019cross, grauman2024ego, damen2022rescaling, ben2021ikea} and introduce the  \textbf{P}rocedural \textbf{R}easoning \textbf{O}ver \textbf{S}tate \textbf{E}volution Benchmark (\ourevaldataset), built on CaptainCook4D~\citep{peddi2024captaincook4d}, which contrasts valid reordered plans with invalid sequences closer to the filmed order, testing task dependencies rather than sequence familiarity. For example, a filmed recipe adds chili, then peels and grates cucumber before adding it to curd and combining. A valid plan interleaves adding chili between peeling and grating, unusually separating two related steps, while an invalid plan preserves their familiar grouping but reverses the required peel–grate order (see Fig.~\ref{fig:prose}). Together, these benchmarks assess state tracking and action consequence prediction across diverse real-world activities.
For online mistake detection, we evaluate across four datasets~\citep{peddi2024captaincook4d, schoonbeek2024industreal, wang2023holoassist, wen2026impact} spanning diverse tasks and mistake types, from procedural to execution errors. \ourmethodspace outperforms substantially larger video models, VLMs, and language-based world models trained on far more data in planning, while transferring effectively to online mistake detection. These results highlight the promise of moving beyond observation prediction toward persistent world states that generalize across tasks.


%
\section{Related Work}
\label{sec:rw}

\paragraph{Observation-Space World Models.} Visual world models learn dynamics for planning. Generative approaches predict pixels~\citep{wan2025wan, yan2021videogpt, van2017neural, rombach2022high, bar2025navigation, bai2026whole, agarwal2025cosmos, yang2023learning, pallotta2026egocontrol, bruce2024genie}, which is costly and often unnecessary for planning, especially over long horizons where real-world uncertainty makes precise visual predictions infeasible. Others predict pretrained visual features~\citep{oquab2023dinov2, simeoni2025dinov3, zhou2024dino, baldassarre2025back}, while Joint-Embedding Predictive Architectures (JEPAs) learn features and dynamics~\citep{maes2026leworldmodel, kuang2026lpwm, kuang2026rectified, balestriero2025lejepa, wu2026visreg}. Hierarchical world models~\citep{zhang2026h, zhang2026hierarchical} learn multi-scale dynamics to guide long-horizon planning. 

However, predicting future observations or their embeddings, even across temporal scales, does not resolve partial observability: visually similar observations may reflect different underlying states, while relevant interaction consequences may no longer be visible. Furthermore, complex goals are difficult to specify as an observation~\citep{tran2026egoexo, zhang2026h, bar2025navigation, bai2026whole} and may require external Vision-Language Models (VLMs) for verification~\citep{luo2024vision, pacaud2025guardian, ma2026adaptive}. We instead learn dynamics over history-conditioned states, enabling planning toward desired states rather than individual future observations.

\vspace{-1.25em}
\paragraph{Persistent State Representations.}
Other work learns states through recurrent models that integrate past observations and actions~\citep{hafner2019learning, hafner2019dream, hafner2020mastering, hafner2023mastering, li2026contrastive}. However, many rely on image reconstruction~\citep{hafner2019learning, hafner2019dream, hafner2020mastering, hafner2023mastering}, biasing states toward visual details over relevant action consequences. Importantly, these works target constrained reinforcement learning environments, and their reliance on reward prediction further biases states toward specific tasks and environments.
Other approaches represent states in language~\citep{chen2025planning, niu2024schema, chen2023llm, wang2026vagen}, but language can conflate distinct states and actions by omitting spatial, perceptual, and physical information critical for action dynamics. We instead learn persistent, visually grounded states from diverse real-world procedural videos (like Action100M~\citep{chen2026action100m} and HowTo100M~\cite{miech2019howto100m}) through predictive and contrastive learning, without reconstruction or reward supervision.
Our rollout objectives encourage states to retain relevant action consequences, even when no longer visible, for accurate long-horizon prediction. We further ground learned states in language through contrastive alignment, while a goal predictor maps language goals into the state space for language-guided planning.

\begin{figure*}[t]
    \centering
    \includegraphics[width=0.9\textwidth]{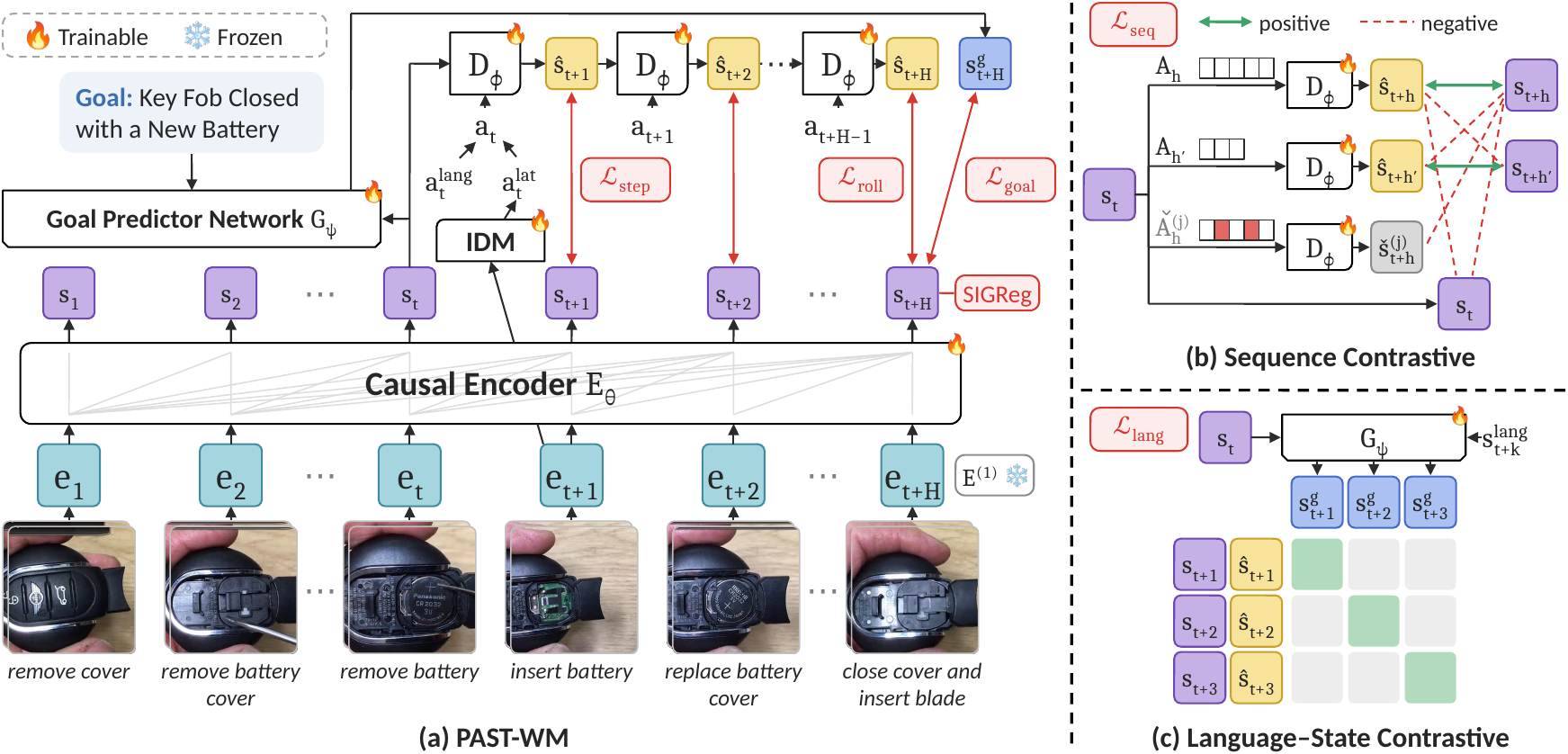}
    \vspace*{-0.1in}
    \caption{\textbf{Overview of \ourmethod.} 
    (a) A causal encoder learns history-conditioned states that retain relevant action consequences. Fused language and latent actions capture semantic intent and physical interactions, while predictive dynamics model state evolution rather than uncertain visual observations. A goal predictor grounds complex language goals in the learned state space. (b) Bidirectional sequence-contrastive learning aligns predicted and encoded states at matching horizons, while contrasting corrupted-action rollouts and mismatched horizons encourages sensitivity to action consequences and temporal progression. (c) Language--state alignment grounds predicted states in semantic changes, enabling language-guided planning.
    }
    \label{fig:method}
    \vspace{-1.25em}
\end{figure*}

\vspace{-1.25em}
\paragraph{Procedural Planning and Mistake Detection.} Prior work leverages instructional videos to learn procedural knowledge~\citep{chen2026action100m, miech2019howto100m, zhukov2019cross, tang2019coin}, including action sequence prediction~\citep{chang2020procedure, wang2023pdpp}, procedural dependency modeling~\citep{seminara2026viterbiplannet, nagasinghe2024not, mao2023action}, and language-based planning~\citep{niu2024schema, chen2025planning}. However, these methods are often limited to fixed action vocabularies~\citep{chang2020procedure, wang2023pdpp, seminara2026viterbiplannet}, and language descriptions~\citep{niu2024schema, patel2023pretrained, seminara2026recipeproceduralplanninggrounding} can conflate states and actions. We learn predictive world states using both language and latent actions, enabling planning over future states rather than action sequences alone.

Online mistake detection identifies procedural and execution errors as they unfold. Existing methods compare observed actions with expected steps~\citep{flaborea2024prego, plini2025ti}, model procedural dependencies~\citep{seminara2024differentiable, lee2026axg}, use visual and motion cues~\citep{patsch2025mistsense, majumder2026mistexitlearningexitearly}, or track execution history~\citep{wen2026provia}. In contrast, we learn persistent world states through multi-step predictive pretraining, enabling transfer to online mistake detection without explicit procedural automata.


\vspace{-1.25em}
\paragraph{Latent Action Learning.} World models often rely on action annotations, which are difficult to obtain at scale. Latent action models address this by learning an Inverse Dynamics Model (IDM) to infer actions from observed transitions. Prior work learns latent actions from unlabeled video in controlled settings~\citep{schmidt2024learning,bruce2024genie}, visuomotor control~\citep{ye2025latent}, and in-the-wild videos~\citep{garrido2026learning}. Recent work combines latent and language actions to predict visual features for robot control~\citep{liu2026wla}. However, these approaches learn dynamics over pretrained visual features~\citep{garrido2026learning, bruce2024genie, ye2025latent, liu2026wla} not optimized to preserve relevant action consequences. This limits their ability to capture the persistent state changes. Instead, we jointly learn history-conditioned states, inverse and forward dynamics in a JEPA framework, combining semantic language actions with fine-grained latent actions. Jointly learning states and dynamics enables prediction of how actions change the underlying state, rather than visual observations.

\section{\ourmethodspace}
\label{sec:method}
\begin{figure}[t]
    \centering
    \includegraphics[width=\columnwidth]{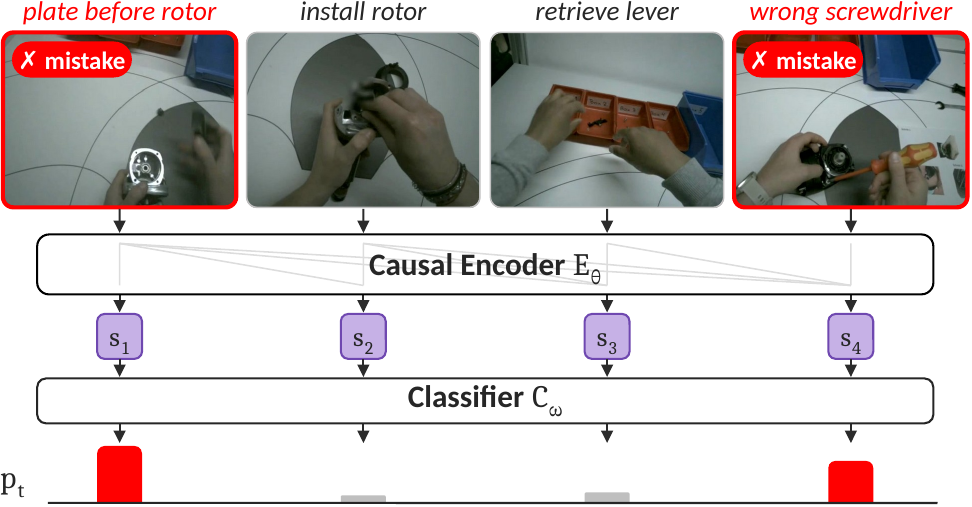}
    \caption{\textbf{Online mistake detection.} A causal encoder aggregates past and current clips into a history-conditioned state $s_t$, which a classifier uses to predict the current step's mistake probability $p_t$.}
    \label{fig:mistakes}
    \vspace{-1.75em}
\end{figure}

We introduce \ourmethodspace (Fig.~\ref{fig:method}), describing our method (Sec.~\ref{sec:wm}), planning framework (Sec.~\ref{sec:planning}, Fig.~\ref{fig:prose}), and adaptation for online mistake detection (Sec.~\ref{sec:method_omd}, Fig.~\ref{fig:mistakes}).

\subsection{Method}
\label{sec:wm}


We jointly learn a history-conditioned state encoder, fused language and latent action representations, and an action-conditioned dynamics model (see Fig.~\ref{fig:method}a). We segment videos into non-overlapping, variable-duration clips $c_1,\ldots,c_t$, uniformly sampling 8 frames per clip. Clips can be obtained through unsupervised temporal segmentation~\citep{chen2026action100m,sarfraz2021temporally} or learned segmenters~\citep{wen2026provia}. Each clip $c_i$ has a language action $a_i^{\mathrm{lang}}$, which can be generated by a VLM~\citep{chen2026action100m}. We construct accumulated language states $s_i^{\mathrm{lang}}$ by recurrently updating $s_{i-1}^{\mathrm{lang}}$ with a VLM given clip $c_i$.

\vspace{-1.25em}
\paragraph{State Representation.} Long-horizon world modeling requires retaining relevant state changes, even when they become unobservable. A frozen encoder $E^{(1)}$ maps each clip $c_i$ to features $e_i = E^{(1)}(c_i) \in \mathbb{R}^{8 \times d}$. To embed observations, language actions, and goals in a shared space, we use PerceptionEncoder-G (PE-G)~\citep{bolya2026perception} as $E^{(1)}$, though other vision-language encoders are possible. A learned causal transformer $E^{(2)}_\theta$ aggregates these features into a history-conditioned state $s_t = E^{(2)}_\theta(e_{1:t}) \in \mathbb{R}^d$. We apply SIGReg~\citep{balestriero2025lejepa, maes2026leworldmodel} to states within videos and across batches to prevent collapse. We jointly train the state encoder with the dynamics model and language-grounding objectives below.

\vspace{-1.25em}
\paragraph{Action Representation.} We fuse language and latent actions to capture complementary semantic and physical information. For each transition $s_t \to s_{t+1}$, we encode the language action $\ell_{t+1}$ as $a_t^{\mathrm{lang}} = E^{(1)}(\ell_{t+1})$ and infer $a_t^{\mathrm{lat}} = \mathrm{IDM}(E^{(1)}(c_{t+1}))$ using a sparse VCM-regularized IDM~\citep{garrido2026learning}. We fuse them into $a_t = \mathcal{F}_{\eta}(a_t^{\mathrm{lang}}, a_t^{\mathrm{lat}})$. During training, we sample fused (50\%), language-only (25\%), or latent-only (25\%) actions independently per transition to support prediction from either modality.

\vspace{-1.25em}
\paragraph{Dynamics Model.} Given state $s_t$ and action $a_t$, our dynamics model $D_\phi$ predicts the next state $s'_{t+1} = D_\phi(s_t, a_t)$ supervised by a one-step loss, $\mathcal{L}_{\mathrm{step}} = \|D_\phi(s_t,a_t) - s_{t+1}\|_2^2$. To learn states that encode relevant state information for future dynamics, we autoregressively roll out an action sequence $A=(a_t,\ldots,a_{t+H-1})$ from $s_t$ using $D_\phi$,
obtaining $\hat{s}_{t+k}^{A}$, supervised by
$\mathcal{L}_{\mathrm{roll}} =
\sum_{k=1}^{H}\|\hat{s}_{t+k}^{A}-s_{t+k}\|_2^2$.

We use contrastive learning to encourage action-sensitive dynamics and temporally discriminative states. For anchor $q$, positive $p$, and candidate set $\mathcal{C}$, we define:
\begin{equation}
    \mathcal{L}_{\mathrm{NCE}}(q,p,\mathcal{C})
    = -\log
    \frac{\exp(\mathrm{sim}(q,p)/\tau)}
    {\sum_{v\in\mathcal{C}}\exp(\mathrm{sim}(q,v)/\tau)},
\end{equation}
where $\mathrm{sim}(x,y)=-\|P(x)-P(y)\|_2^2/d_P$, with a $d_P$-dimensional projection $P$ and loss-specific temperature $\tau$.

The single-step loss contrasts $s_{t+1}$ with predictions under the correct action and eight batch-sampled negative actions. To encourage consistency across semantically equivalent actions, we replace the latent action in 25\% of positives with one from a semantically matched clip, retaining the original language action (see Supp.~\ref{sec:supp_obj}). Defining $\mathcal{C}^{\mathrm{single}}_t = \{D_\phi(s_t,a_t)\} \cup \{D_\phi(s_t,a_b)\}_{b\in\mathcal{N}_t}$, where $\mathcal{N}_t$ indexes eight batch-sampled negative actions, we minimize $\mathcal{L}_{\mathrm{single}} = \mathcal{L}_{\mathrm{NCE}}\big(s_{t+1}, D_\phi(s_t,a_t), \mathcal{C}^{\mathrm{single}}_t\big)$.

We extend contrastive learning to action sequences with a bidirectional sequence loss $\mathcal{L}_{\mathrm{seq}}$ (see Fig.~\ref{fig:method}b). From $s_t$, we roll out the original actions to $K$ sampled horizons $h_1 < \dots < h_K$, obtaining $\hat{s}_{t+h_k}$. At each horizon, we perturb 30--50\% of actions through permutation or same-video temporal replacement, then roll out the resulting $M$ sequences to obtain $\check{s}^{(j)}_{t+h_k}$. The forward loss matches each encoded state $s_{t+h_k}$ to its correct rollout $\hat{s}_{t+h_k}$ against corrupted rollouts and predictions at other horizons, while the reverse loss matches each predicted state to its corresponding encoded state against states at other horizons. Including $s_t$ as a negative in both directions, we define $\mathcal{C}^{\rightarrow}_k = \{\hat{s}_{t+h_{k'}}\}_{k'=1}^{K} \cup \{\check{s}^{(j)}_{t+h_k}\}_{j=1}^{M} \cup \{s_t\}$ and $\mathcal{C}^{\leftarrow}_k = \{s_{t+h_{k'}}\}_{k'=1}^{K} \cup \{s_t\}$, with losses:
\begin{align}
    \mathcal{L}_{\rightarrow}
    &= \frac{1}{K}\sum_{k=1}^{K}\mathcal{L}_{\mathrm{NCE}}\big(s_{t+h_k},\, \hat{s}_{t+h_k},\, \mathcal{C}^{\rightarrow}_k\big), \\
    \mathcal{L}_{\leftarrow}
    &= \frac{1}{K}\sum_{k=1}^{K}\mathcal{L}_{\mathrm{NCE}}\big(\hat{s}_{t+h_k},\, s_{t+h_k},\, \mathcal{C}^{\leftarrow}_k\big).
\end{align}

Action negatives encourage sensitivity to actions and ordering, while temporal negatives distinguish states across horizons. We combine them as $\mathcal{L}_{\mathrm{seq}} = \frac{1}{2}(\mathcal{L}_{\rightarrow}+\mathcal{L}_{\leftarrow})$ and define $\mathcal{L}_{\mathrm{act}} = \frac{1}{2}(\mathcal{L}_{\mathrm{single}}+\mathcal{L}_{\mathrm{seq}})$. Gradients flow through the state encoder, dynamics model, IDM, and action fuser. 

\vspace{-1.25em}
\paragraph{Language Goal Specification and Grounding.}
Observation goals are limited to visual outcomes, while language goals can express complex states beyond direct observation (See Fig.~\ref{fig:teaser}a). We learn a goal predictor $G_\psi$ mapping state $s_t$ and language goal $g$ to $s^g = G_\psi(s_t, E^{(1)}(g))$. We train $G_\psi$ to regress state $s_{t+k}$ from its language description $s^{\mathrm{lang}}_{t+k}$ using $\mathcal{L}_{\mathrm{goal}} = \|G_\psi(\mathrm{sg}(s_t), E^{(1)}(s^{\mathrm{lang}}_{t+k})) - \mathrm{sg}(s_{t+k})\|_2^2$, where stop-gradient $\mathrm{sg}(\cdot)$ restricts training to $G_\psi$.

We further use contrastive supervision to distinguish language-specified state changes (see Fig.~\ref{fig:method}c). At each rollout step $k=1,\ldots,H$, the goal predictor produces
$s^g_{t+k} = G_\psi(\mathrm{sg}(s_t), E^{(1)}(s^{\mathrm{lang}}_{t+k}))$.
Both encoded and predicted states, $\mathcal{U}_k = \{s_{t+k},\hat{s}_{t+k}\}$, are matched to this goal against negatives from other rollout steps and videos:
\begin{equation}
    \mathcal{L}_{\mathrm{lang}}
    = \frac{1}{2H}\sum_{k=1}^{H}
    \sum_{u \in \mathcal{U}_k}
    \mathcal{L}_{\mathrm{NCE}}
    \big(P_{\mathrm{lang}}(u),\, s^g_{t+k},\, \mathcal{G}_{t,k}\big),
\end{equation}
where $P_{\mathrm{lang}}$ is a shared learned linear projection, $\mathcal{G}_{t,k}$ contains the positive and negative goals, and $\tau=0.1$. Negatives from other rollout steps share the initial state but different language goals. This loss trains $E^{(2)}_\theta$, $D_\phi$, $P_{\mathrm{lang}}$ and $G_\psi$, detaching only $G_\psi$'s input state.


\subsection{Planning}
\label{sec:planning}
We next describe goal-directed planning with   \ourmethod. The model evaluates candidate action sequences, including invalid ones, and selects the sequence whose predicted outcome best matches the goal. Given observation history $c_{1:t}$, we encode $s_t = E_\theta^{(2)}(E^{(1)}(c_{1:t}))$ and construct goal state $s^g$. For image goals, as in WorldPrediction~\citep{chen2025worldprediction}, we append goal features $v_g$ to the history and encode $s^g = E^{(2)}_\theta(E^{(1)}(v_{1:t}), E^{(1)}(v_g))$. For language goals $g$, we predict $s^g = G_\psi(s_t, E^{(1)}(g))$. We roll out each candidate $A \in \mathcal{A}$ from $s_t$ to obtain its predicted terminal state $\hat{s}_{t+H}^{A}$, then select $A^* = \arg\min_{A \in \mathcal{A}} \|\hat{s}_{t+H}^{A} - s^g\|_2^2$. This enables planning in learned state space without generating future visual observations (Fig.~\ref{fig:prose}b).

\subsection{Online Mistake Detection}
\label{sec:method_omd} We finetune \ourmethodspace for Online Mistake Detection (OMD). Following PROVIA~\citep{wen2026provia}, given correct reference videos and a streaming video, we detect mistakes online using past and current observations. We causally predict step boundaries and assign mistake probabilities to each clip.

\vspace{-1.25em}
\paragraph{Model.}
We encode the latest $H=25$ clips with our causal state encoder $E_\theta$ and predict mistake probabilities using a lightweight classification head $C_\omega$ (LayerNorm + Linear), yielding $p_t = \sigma(C_\omega(s_t))$. We jointly finetune $E_{\theta}^{(2)}$ and $C_\omega$.

\vspace{-1.25em}
\paragraph{Training.} We combine weighted binary cross-entropy for class imbalance with a multi-positive contrastive loss aligning correct same-step executions while separating mistakes and other steps. A preservation loss regularizes finetuned states toward the pretrained \ourmethod. The objective is $\mathcal{L} = \mathcal{L}_{\mathrm{BCE}} + \mathcal{L}_{\mathrm{NCE}} + \mathcal{L}_{\mathrm{pres}}$. We finetune \ourmethodspace per dataset, jointly across tasks
(details in Supp.~\ref{sec:supp_omd_ft}).
\section{\ourevaldataset}
\label{sec:procstate}

\begin{figure*}[t]
    \centering
    \includegraphics[width=\textwidth]{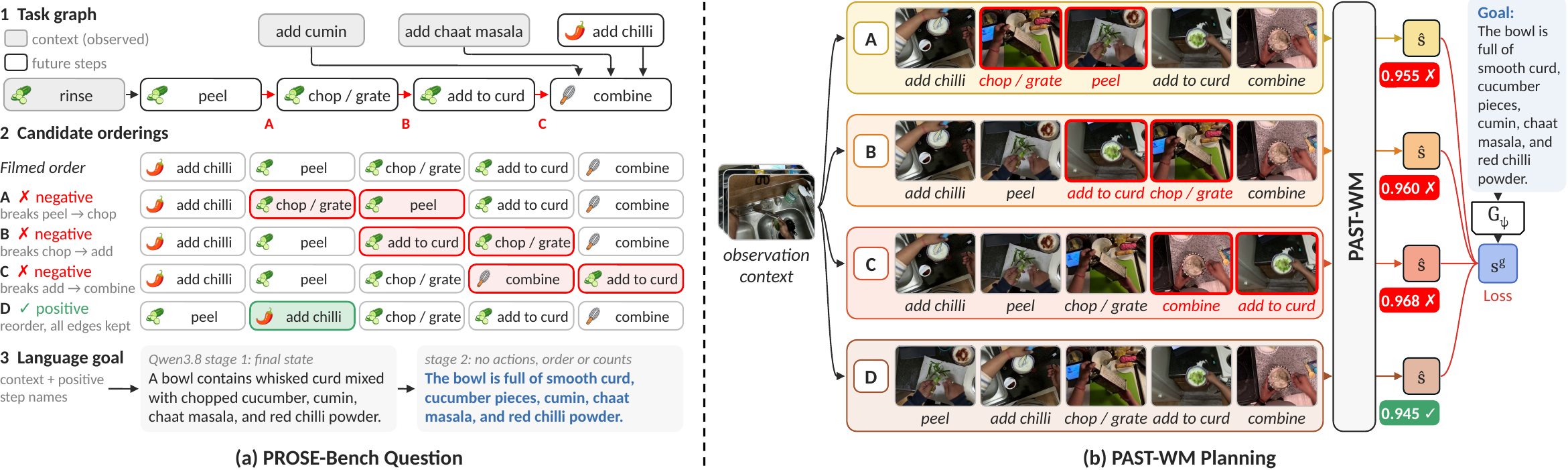}
    \caption{\textbf{\ourevaldataset.} (a) Question construction from CaptainCook4D. A task graph defines step dependencies. The positive (D) reorders steps while preserving dependencies, whereas negatives (A–C) remain close to the filmed order but each violate one dependency (red). These negatives require reasoning about state changes rather than familiar action orderings. Language goals express complex desired states, while providing a natural interface for AR assistants and robots. (b) Given observation context, a language goal, and four candidate plans represented by clips from other recordings, \ourmethodspace selects the plan whose predicted state is closest to the goal.}
    \label{fig:prose}
    \vspace{-1.75em}
\end{figure*}

We introduce the Procedural Reasoning Over
State Evolution Benchmark (\ourevaldataset) to evaluate language-guided planning that requires reasoning about true state evolutions rather than simply familiar action orderings. WorldPrediction~\citep{chen2025worldprediction} evaluates world modeling and multi-step planning across diverse tasks using image goals. However, a single image cannot specify complex target states that are not directly observable. Language goals can express such states while providing a natural human interface for augmented reality assistants and robots. WorldPrediction also uses randomly permuted negatives, potentially allowing models to leverage familiar action orderings. To complement this, \ourevaldatasetspace reorders valid plans while constructing dependency-violating negatives that more closely resemble the filmed order, encouraging reasoning about state evolution rather than sequence familiarity.

Following WorldPrediction, models select among four candidate plans given observation context and a goal, with steps represented by donor-video clips to prevent visual leakage of the filmed order (Fig.~\ref{fig:prose}b). We construct questions from correct CaptainCook4D~\citep{peddi2024captaincook4d} demonstrations and their annotated step-dependency graphs (Fig.~\ref{fig:prose}a), each with 2--3 context steps and 5--7 steps to plan. The positive reorders filmed steps while preserving all dependencies, whereas three negatives differ by only 1--2 swaps from the filmed order, each violating one dependency. Thus, invalid plans more closely resemble the filmed sequence than the positive. We use a VLM~\citep{qwen38} to summarize the expected outcome, then rewrite it as a final state description without actions or leaked ordering (Fig.~\ref{fig:prose}a). The benchmark contains 515 questions (412 test, 103 validation) across 159 recordings and 24 recipes. Details in Supp.~\ref{sec:supp_bench}; examples in Supp.~Figs.~\ref{fig:supp_cc4d_00455}--\ref{fig:supp_cc4d_00110}.

\section{Experiments and Results}
\label{sec:exp_and_res}
We first present the experimental setup, then evaluate \ourmethodspace on procedural planning (Sec.~\ref{sec:exp_pp}) and online mistake detection (Sec.~\ref{sec:exp_omd}).

\vspace*{-0.1in}
\paragraph{Training Data.} We train on the public 10\% subset of Action100M~\citep{chen2026action100m,miech2019howto100m} (95k videos, 11.6k hours). Using its feature-based temporal segmentation, we construct sequences of non-overlapping 2--15 s clips, each paired with VLM-generated action and state annotations. Similar to VLWM~\citep{chen2025planning} we use a VLM~\citep{qwen38} to only retain physical actions with meaningful state changes. For goal prediction and language grounding, we additionally use a VLM~\citep{qwen38} to recurrently generate state descriptions after each clip, conditioned on prior context (details in Supp.~\ref{sec:supp_data}; examples in Supp.~Figs.~\ref{fig:supp_seq_frittata}--\ref{fig:supp_seq_gift}). Architecture and optimization details are in Supp.~\ref{sec:supp_arch} and~\ref{sec:supp_optim}.

\subsection{Procedural Planning}
\label{sec:exp_pp}

\vspace{0.1in}

\noindent\textbf{Evaluation Data.}
We evaluate on WorldPrediction~\citep{chen2025worldprediction}, which tests single-step world modeling (WP-WM) and multi-step procedural planning (WP-PP) through candidate action selection, and our new \ourevaldatasetspace (Sec.~\ref{sec:procstate}). Together, these benchmarks span diverse real-world activities, including cooking~\citep{grauman2024ego,damen2022rescaling,tang2019coin,zhukov2019cross,peddi2024captaincook4d}, household repair~\citep{tang2019coin,zhukov2019cross}, furniture assembly~\citep{ben2021ikea}, and healthcare~\citep{grauman2024ego}.

\noindent\textbf{Evaluation Protocol.} Both benchmarks provide visual context (an image for WorldPrediction; 8-frame clips for \ourevaldataset), candidate action sequences (8-frame donor-video clips), and a goal (image for WorldPrediction; language for \ourevaldataset) (see Fig.~\ref{fig:prose}b). For methods using language, a VLM~\citep{qwen38} converts action clips to language actions and WorldPrediction goal images to language goals. Models select the best plan for the goal.

\noindent\textbf{Baselines.} We evaluate $4$ baseline categories: pixel prediction (Generative Video World Models), language-based reasoning (Socratic LLMs, VLWM-critic), and vision-language based reasoning (VLMs, OEPP, VL-JEPA-SFT):

\begin{itemize}[leftmargin=*]

\item \noindent\textbf{Generative Video World Models} generate videos from the last context frame and language actions, scoring against image goals using LPIPS and language goals using a VLM~\citep{qwen38}. We evaluate Wan2.2-TI2V-5B~\citep{wan2025wan}, LTX-Video 0.9.8-2B~\citep{hacohen2024ltx}, and Cosmos-Predict2-2B~\citep{nvidia2025cosmospredict2}.

\item \noindent\textbf{Socratic LLMs} select candidate plans through language-based reasoning over the language actions. We evaluate InternVideo3~\citep{yan2026internvideo3}, InternVL3.5~\citep{wang2025internvl3}, Qwen3.8~\citep{qwen38}, Gemma 4~\citep{team2026gemma}, GPT-6-Astra, and GPT-5.6-Terra.

\item \noindent\textbf{VLWM-critic}~\citep{chen2025planning} is a language world model that predicts actions and state changes, using a learned critic to evaluate candidate plans from their predicted outcomes. VLWM uses 180k videos (19.2k hours) and text data; we report its published WP-PP result without retraining.

\item \noindent\textbf{VLMs} reason over the visual inputs to select a candidate. We evaluate the same models as Socratic LLMs.

\item \noindent\textbf{OEPP}~\citep{wu2024open} uses MLP, Transformer~\citep{vaswani2017attention}, or PDPP~\citep{wang2023pdpp} planners to predict action embeddings and rank candidates by distance. We replace VideoCLIP~\citep{xu2021videoclip} with PE-G~\citep{bolya2026perception} and match our training data for a fair comparison. Each horizon requires a separate model. PDPP requires at least three steps, precluding WP-WM evaluation.

\item \noindent\textbf{VL-JEPA-SFT}~\citep{chen2026vl} is a vision-language joint-embedding model that predicts continuous text embeddings. We report its supervised fine-tuned variant on WP-WM, as it supports only single-step prediction.






\end{itemize}

\begin{table}[t]
\centering
\scriptsize
\setlength{\tabcolsep}{3pt}
\renewcommand{\arraystretch}{1.05}
\resizebox{\columnwidth}{!}{%
\begin{tabular}{lcccc}
\toprule
\textbf{Method} & \shortstack{\textbf{Trainable}\\\textbf{Params}}
& \textbf{WP-WM} $\uparrow$ & \textbf{WP-PP} $\uparrow$ & \textbf{\ourevaldataset} $\uparrow$ \\
\midrule
Random & -- & 25.0 & 25.0 & 25.0 \\
\midrule
\multicolumn{5}{l}{\textit{Generative Video World Models}} \\
LTX-Video 0.9.8-2B & 2B & 28.5 & 22.3 & 28.6 \\
Cosmos-Predict2-2B & 2B & 28.4 & 24.6 & 24.5 \\
Wan2.2-TI2V-5B & 5B & 27.1 & 23.8 & 27.9 \\
\midrule
\multicolumn{5}{l}{\textit{Socratic LLMs}} \\
InternVideo3  & 8B  & 54.4 & 32.3 & 20.1 \\
InternVL3.5   & 14B & 51.4 & 39.6 & 23.5 \\
Qwen3.8       & 27B & 56.1 & 36.9 & 20.1 \\
Gemma 4       & 31B & 54.1 & 36.0 & 25.2 \\
\textcolor{black!55}{GPT-6 Astra}   & \textcolor{black!55}{--} & \textcolor{black!55}{61.1} & \textcolor{black!55}{42.9} & \textcolor{black!55}{43.4} \\
\textcolor{black!55}{GPT-5.6 Terra} & \textcolor{black!55}{--} & \textcolor{black!55}{59.4} & \textcolor{black!55}{43.7} & \textcolor{black!55}{32.3} \\
\midrule
\multicolumn{5}{l}{\textit{VLMs}} \\
InternVideo3  & 8B  & 44.9 & 29.1 & 24.5 \\
InternVL3.5   & 14B & 45.8 & 36.9 & 22.6 \\
Qwen3.8       & 27B & 58.9 & 40.5 & 17.2 \\
Gemma 4       & 31B & \textbf{67.3} & 39.4 & 24.0 \\
\textcolor{black!55}{GPT-6 Astra}   & \textcolor{black!55}{--} & \textcolor{black!55}{86.4} & \textcolor{black!55}{80.6} & \textcolor{black!55}{71.8} \\
\textcolor{black!55}{GPT-5.6 Terra} & \textcolor{black!55}{--} & \textcolor{black!55}{68.3} & \textcolor{black!55}{55.4} & \textcolor{black!55}{49.8} \\
\midrule
\multicolumn{5}{l}{\textit{Specialized Models}} \\
OEPP-MLP         & 409M   & 58.0 & 30.4 & 31.3 \\
OEPP-Transformer & 513M   & 56.2 & 35.4 & 31.1 \\
OEPP-PDPP        & 343M   & --   & 35.6 & 34.9 \\
VLWM-critic      & 1B     & --   & 45.4 & -- \\
VL-JEPA-SFT      & 1.6B   & \underline{65.7} & -- & -- \\
\midrule
\multicolumn{5}{l}{\textit{Ablations of \ourmethod}} \\
Obs-WM            & 378M & 62.5 & 37.9 & 33.2 \\
w/o Rollout       & 378M & 58.9 & 22.4 & 29.9 \\
w/o Goal Align.   & 378M & 64.0 & \underline{47.8} & 25.8 \\
w/o Lang. Action  & 378M & 43.4 & 36.2 & \underline{35.1} \\
w/o Latent Action & 378M & 42.8 & 30.2 & 31.5 \\
\midrule
\textbf{\ourmethod} & 378M & 65.6 & \textbf{49.6} & \textbf{37.6} \\
\bottomrule
\end{tabular}%
}
\caption{\textbf{Procedural planning results.}
We report selection accuracy (\%) on WorldPrediction single-step world modeling (WP-WM), multi-step procedural planning (WP-PP), and \ourevaldataset; higher is better. Bold and underline denote the top two non-proprietary results; proprietary models, shown in \textcolor{black!55}{gray}, perform best overall. \textbf{\ourmethodspace} outperforms all open-source baselines on both planning benchmarks while remaining competitive on WP-WM, highlighting the benefits of persistent, predictive states for reasoning about cumulative action consequences.}
\label{tab:pp_results}
\vspace{-2em}
\end{table}

\noindent\textbf{\ourmethod} is our model, which jointly learns history-conditioned states, fused language and latent actions, and predictive dynamics with language-grounded goals.

\begin{table*}[t]
    \centering
    \footnotesize
    \setlength{\tabcolsep}{3pt}
    \resizebox{0.9\textwidth}{!}{
    \begin{tabular}{lcccccccc}
        \toprule
        & \multicolumn{2}{c}{\textbf{CaptainCook4D}}
        & \multicolumn{2}{c}{\textbf{IndustReal}}
        & \multicolumn{2}{c}{\textbf{HoloAssist}}
        & \multicolumn{2}{c}{\textbf{IMPACT-ego}} \\
        \cmidrule(lr){2-3}
        \cmidrule(lr){4-5}
        \cmidrule(lr){6-7}
        \cmidrule(lr){8-9}
        Method
        & AP $\uparrow$ & AUROC $\uparrow$
        & AP $\uparrow$ & AUROC $\uparrow$
        & AP $\uparrow$ & AUROC $\uparrow$
        & AP $\uparrow$ & AUROC $\uparrow$ \\
        \midrule
        Causal-TCN
            & $.336{\pm}.007$ & $.527{\pm}.014$
            & $.148{\pm}.040$ & $.616{\pm}.055$
            & $.111{\pm}.012$ & $.633{\pm}.002$
            & $.127{\pm}.009$ & $.546{\pm}.008$ \\
        Controlled PREGO
            & $.330{\pm}.003$ & $.496{\pm}.007$
            & $.133{\pm}.010$ & $.612{\pm}.008$
            & $.057{\pm}.002$ & $.540{\pm}.007$
            & $.086{\pm}.002$ & $.442{\pm}.006$ \\
        MistSense-RGB-style
            & $.346{\pm}.006$ & $.522{\pm}.018$
            & $.101{\pm}.007$ & $.567{\pm}.028$
            & $.105{\pm}.009$ & $.625{\pm}.008$
            & $.134{\pm}.009$ & $.548{\pm}.010$ \\
        PROVIA
            & $.364{\pm}.024$ & $.554{\pm}.018$
            & $.153{\pm}.029$ & $.625{\pm}.022$
            & $.131{\pm}.011$ & $.670{\pm}.009$
            & $.147{\pm}.008$ & $.567{\pm}.007$ \\
        PROVIA-PE-G
            & $.322{\pm}.012$ & $.508{\pm}.019$
            & $.141{\pm}.006$ & $.623{\pm}.015$
            & $.136{\pm}.006$ & $\mathbf{.671{\pm}.003}$
            & $.112{\pm}.003$ & $.521{\pm}.003$ \\
        \midrule
        Obs-WM-OMD
            & $.366{\pm}.011$ & $.539{\pm}.016$
            & $.158{\pm}.067$ & $.619{\pm}.068$
            & $.140{\pm}.003$ & $.661{\pm}.005$
            & $.132{\pm}.006$ & $.572{\pm}.020$ \\
        \ourmethodspace w/o Rollout-OMD
            & $.471{\pm}.006$ & $.603{\pm}.006$
            & $.168{\pm}.053$ & $.638{\pm}.059$
            & $.141{\pm}.002$ & $.661{\pm}.004$
            & $.147{\pm}.001$ & $.591{\pm}.007$ \\
        \midrule
        \ourmethod-OMD
            & $\mathbf{.479{\pm}.025}$ & $\mathbf{.613{\pm}.017}$
            & $\mathbf{.209{\pm}.055}$ & $\mathbf{.656{\pm}.043}$
            & $\mathbf{.146{\pm}.005}$ & $.667{\pm}.001$
            & $\mathbf{.151{\pm}.009}$ & $\mathbf{.599{\pm}.011}$ \\
        \bottomrule
    \end{tabular}
    }
    \caption{\textbf{Online Mistake Detection Results.} Average Precision (AP) measures step-level average precision, while Area Under ROC (AUROC) measures the ability to distinguish incorrect from correct steps. Across four egocentric datasets spanning diverse tasks and mistake types, \textbf{\ourmethodspace} achieves the best results on 7 of 8 metrics, highlighting how large-scale action-conditioned predictive pretraining from video yields strong transferable states for mistake detection. Results are mean $\pm$ SD over three training seeds.}
    \label{tab:mistake_detection}
    \vspace{-1.75em}
\end{table*}

\vspace{-1.25em}
\paragraph{Planning Results.} Procedural planning requires reasoning about how actions change states, including consequences no longer visible. Table~\ref{tab:pp_results} shows that \ourmethodspace achieves 65.6\%, 49.6\%, and 37.6\% on WP-WM, WP-PP, and \ourevaldataset, respectively. Although proprietary VLMs remain stronger, \ourmethodspace performs comparably to VL-JEPA-SFT (65.7\%) and Gemma 4 (67.3\%) on single-step WP-WM, while outperforming all open-source baselines on both multi-step planning benchmarks with only 378M trainable parameters and substantially less training data. This highlights how persistent state modeling becomes more valuable when planning requires reasoning over cumulative action consequences. Notably, our 378M-parameter \ourmethodspace outperforms all $\leq 1B$ models on all planning tasks (and many larger ones).

Generative video world models perform near chance throughout. Their reliance on visual observations limits planning: distinct states are conflated by partial observability, while visual uncertainty compounds over long horizons. Instead, \ourmethodspace retains relevant action consequences in compact states conditioned by history, predicting state evolution rather than exact video. Language-based methods also struggle: Socratic LLMs reach at most 43.7\% and 25.2\% on WP-PP and \ourevaldataset, while VLWM-critic achieves 45.4\% on WP-PP. Textual representations can conflate distinct states and actions, whereas \ourmethodspace combines visual and semantic information to effectively model them, enabling more accurate state dynamics and planning. Vision-language baselines fall short: open-source VLMs reach at most 40.5\% and 24.5\%, while OEPP planners achieve 35.6\% and 34.9\%. These approaches lack explicit persistent state modeling, limiting long-horizon reasoning. 

In contrast, \ourmethodspace learns persistent world states and predictive dynamics, enabling planning through multi-step state evolution. \ourevaldatasetspace highlights this distinction, where valid plans deviate from the demonstrated order while invalid sequences more closely resemble it but violate procedural dependencies. By modeling states, \ourmethodspace evaluates plans by predicted outcomes rather than familiar action orderings, improving performance. Supp.~Figs.~\ref{fig:supp_cc4d_00455}--\ref{fig:supp_wp_09} and the \href{https://vision.cs.utexas.edu/projects/PAST-WM/}{project page} show examples.

We ablate persistent states, multi-step supervision, language grounding, and action representations. Obs-WM replaces the history-conditioned encoder with an observation encoder and a 7-clip dynamics context, reducing WP-PP and \ourevaldatasetspace by 11.7 and 4.4 points. Removing multi-step losses ($\mathcal{L}_{\mathrm{roll}}$ and $\mathcal{L}_{\mathrm{seq}}$) drops WP-PP below chance (22.4\%) and \ourevaldatasetspace by 7.7 points, highlighting their role in learning states that retain relevant action consequences. Without language--state alignment ($\mathcal{L}_{\mathrm{lang}}$), \ourevaldatasetspace drops 11.8 points to near chance (25.8\%), highlighting the value of semantic grounding for language-guided planning. Removing latent or language actions reduces WP-PP by 19.4 and 13.4 points, respectively, demonstrating complementary roles in state prediction. These results demonstrate that learning persistent, visually and semantically grounded world states through multi-step predictive modeling enables accurate prediction of state evolution and effective planning.


\subsection{Online Mistake Detection}
\label{sec:exp_omd}

\paragraph{Evaluation Protocol.} Following PROVIA~\citep{wen2026provia}, we evaluate step-level online mistake detection on videos containing multiple errors and corrections, spanning four diverse egocentric benchmarks: CaptainCook4D~\citep{peddi2024captaincook4d} (cooking), HoloAssist~\citep{wang2023holoassist} (electronics setup and furniture assembly), IMPACT-ego~\citep{wen2026impact} (power-tool assembly and disassembly), and IndustReal~\citep{schoonbeek2024industreal} (industrial assembly and maintenance tasks), covering procedural and execution errors. We causally segment executions into steps and predict online mistake scores for each step. We evaluate step-level average precision (AP) and area under the ROC curve (AUROC) over ground-truth annotated steps.

\vspace{-1.25em}
\paragraph{Baselines.} We include  PROVIA~\citep{wen2026provia} and its baselines.

\begin{itemize}[leftmargin=*]

\item \noindent\textbf{Causal-TCN} is a supervised temporal convolutional network that predicts mistake scores from causal features.

\item \noindent\textbf{Controlled PREGO}~\citep{flaborea2024prego} adapts PREGO by recognizing steps and identifying deviations from anticipated action sequences learned from correct demonstrations.

\item \noindent\textbf{MistSense-RGB-style}~\citep{patsch2025mistsense} adapts MistSense using its RGB-based Video-Q-Former without hand-pose inputs or language-based explanations.

\item \noindent\textbf{PROVIA}
\citep{wen2026provia} tracks procedural execution
through a learned factual state and a probabilistic
belief over procedural progress and step correctness. We also evaluate \textbf{PROVIA-PE-G}, replacing DINOv2-S~\citep{oquab2023dinov2} with PE-G~\citep{bolya2026perception} features for a matched backbone, using CLS embeddings except spatial embeddings for IMPACT-ego.




\end{itemize}

\vspace{-1.25em}
\paragraph{\ourmethod-OMD} denotes our finetuned model.

\vspace{-1.25em}
\paragraph{Online Mistake Detection Results. } Mistake detection requires assessing actions and evolving state. Table~\ref{tab:mistake_detection} shows \ourmethodspace achieves best AP across 4 datasets and AUROC on 3, with largest gains over PROVIA~\citep{wen2026provia} on CaptainCook4D (.479 vs. .364) and IndustReal (.209 vs. .153). While PROVIA models execution history with recurrent factual states and procedural progress with probabilistic automata, \ourmethodspace learns persistent states through predictive pretraining on procedural videos, transferring via finetuning without procedure automata. Gains over backbone-matched PROVIA-PE-G highlight benefits of predictive state learning from large-scale video beyond PE-G features.

Ablations further highlight the importance of persistent, predictive world states. Compared to observation-based Obs-WM, \ourmethodspace improves AP across all four datasets, with the largest gain of 11.3 points on CaptainCook4D, demonstrating the advantage of learning persistent world states over observation representations alone. Removing multi-step losses ($\mathcal{L}_{\mathrm{roll}}$ and $\mathcal{L}_{\mathrm{seq}}$) also reduces performance across all datasets, showing that training to predict state evolution over multiple steps further strengthens representations for detecting execution mistakes. Together, these results demonstrate that learning persistent states that capture action consequences enables strong transferability to detecting when executions deviate from expected state evolution. See Supp.~\ref{sec:supp_qual_omd} for examples.
\section{Limitations and Conclusions}
\label{sec:lim_and_conc}

Despite our progress, limitations remain. Our planning selects among candidate action sequences rather than execution. Future work could use predicted world states as waypoints for lower-level planning and closed-loop execution.

We presented \ourmethod, a framework for learning compact, persistent world states through action-conditioned predictive learning from video. Strong results on planning and online mistake detection highlight the value of modeling state evolution beyond visual observations. This work lays the foundation for intelligent systems that reason over long horizons about how the world has changed, how it may evolve, and what actions will achieve desired outcomes.

\section{LLM Usage Statement}
We used ChatGPT throughout the manuscript to refine original drafts, improve clarity and organization, and assist with grammar and editing. Claude Code was similarly used to assist in creating and refining figures based on provided designs and ideas. Claude Code and Codex were also used to assist with code implementation and execution of experiments, including model training, planning evaluations, and online mistake detection evaluations. The authors verified all experiments, results, and text.

\clearpage

{
    \small
    \bibliographystyle{ieeenat_fullname}
    \bibliography{main}

@String(CVPR= {IEEE Conf. Comput. Vis. Pattern Recog.})

@String(ICCV= {Int. Conf. Comput. Vis.})

@String(AAAI = {AAAI})

@String(CVPR  = {CVPR})

@String(ICCV  = {ICCV})

@inproceedings{bar2025navigation,
  title={Navigation world models},
  author={Bar, Amir and Zhou, Gaoyue and Tran, Danny and Darrell, Trevor and LeCun, Yann},
  booktitle={2025 IEEE/CVF Conference on Computer Vision and Pattern Recognition (CVPR)},
  pages={15791--15801},
  year={2025},
  organization={IEEE}
}

@article{bai2026whole,
  title={Whole-body conditioned egocentric video prediction},
  author={Bai, Yutong and Tran, Danny and Bar, Amir and LeCun, Yann and Darrell, Trevor and Malik, Jitendra},
  journal={Advances in Neural Information Processing Systems},
  volume={38},
  pages={164375--164418},
  year={2026}
}

@article{zhou2024dino,
  title={Dino-wm: World models on pre-trained visual features enable zero-shot planning},
  author={Zhou, Gaoyue and Pan, Hengkai and LeCun, Yann and Pinto, Lerrel},
  journal={arXiv preprint arXiv:2411.04983},
  year={2024}
}

@article{agarwal2025cosmos,
  title={Cosmos world foundation model platform for physical ai},
  author={Agarwal, Niket and Ali, Arslan and Bala, Maciej and Balaji, Yogesh and Barker, Erik and Cai, Tiffany and Chattopadhyay, Prithvijit and Chen, Yongxin and Cui, Yin and Ding, Yifan and others},
  journal={arXiv preprint arXiv:2501.03575},
  year={2025}
}

@article{chen2025planning,
  title={Planning with reasoning using vision language world model},
  author={Chen, Delong and Moutakanni, Theo and Chung, Willy and Bang, Yejin and Ji, Ziwei and Bolourchi, Allen and Fung, Pascale},
  journal={arXiv preprint arXiv:2509.02722},
  year={2025}
}

@article{lecun2022path,
  title={A path towards autonomous machine intelligence version 0.9. 2, 2022-06-27},
  author={LeCun, Yann and others},
  journal={Open Review},
  volume={62},
  number={1},
  pages={1--62},
  year={2022}
}

@article{van2017neural,
  title={Neural discrete representation learning},
  author={Van Den Oord, Aaron and Vinyals, Oriol and others},
  journal={Advances in neural information processing systems},
  volume={30},
  year={2017}
}

@article{yang2023learning,
  title={Learning interactive real-world simulators},
  author={Yang, Sherry and Du, Yilun and Ghasemipour, Kamyar and Tompson, Jonathan and Kaelbling, Leslie and Schuurmans, Dale and Abbeel, Pieter},
  journal={arXiv preprint arXiv:2310.06114},
  year={2023}
}

@inproceedings{pallotta2026egocontrol,
  title={Egocontrol: Controllable egocentric video generation via 3d full-body poses},
  author={Pallotta, Enrico and Azar, Sina Mokhtarzadeh and Doorenbos, Lars and Ozsoy, Serdar and Iqbal, Umar and Gall, Juergen},
  booktitle={Proceedings of the IEEE/CVF Conference on Computer Vision and Pattern Recognition},
  pages={4269--4279},
  year={2026}
}

@inproceedings{bruce2024genie,
  title={Genie: Generative interactive environments},
  author={Bruce, Jake and Dennis, Michael D and Edwards, Ashley and Parker-Holder, Jack and Shi, Yuge and Hughes, Edward and Lai, Matthew and Mavalankar, Aditi and Steigerwald, Richie and Apps, Chris and others},
  booktitle={Forty-first international conference on machine learning},
  year={2024}
}

@article{wan2025wan,
  title={Wan: Open and advanced large-scale video generative models},
  author={Wan, Team and Wang, Ang and Ai, Baole and Wen, Bin and Mao, Chaojie and Xie, Chen-Wei and Chen, Di and Yu, Feiwu and Zhao, Haiming and Yang, Jianxiao and others},
  journal={arXiv preprint arXiv:2503.20314},
  year={2025}
}

@article{yan2021videogpt,
  title={Videogpt: Video generation using vq-vae and transformers},
  author={Yan, Wilson and Zhang, Yunzhi and Abbeel, Pieter and Srinivas, Aravind},
  journal={arXiv preprint arXiv:2104.10157},
  year={2021}
}

@inproceedings{rombach2022high,
  title={High-resolution image synthesis with latent diffusion models},
  author={Rombach, Robin and Blattmann, Andreas and Lorenz, Dominik and Esser, Patrick and Ommer, Bj{\"o}rn},
  booktitle={2022 IEEE/CVF conference on computer vision and pattern recognition (CVPR)},
  pages={10674--10685},
  year={2022},
  organization={ieee}
}

@article{baldassarre2025back,
  title={Back to the features: Dino as a foundation for video world models},
  author={Baldassarre, Federico and Szafraniec, Marc and Terver, Basile and Khalidov, Vasil and Massa, Francisco and LeCun, Yann and Labatut, Patrick and Seitzer, Maximilian and Bojanowski, Piotr},
  journal={arXiv preprint arXiv:2507.19468},
  year={2025}
}

@article{oquab2023dinov2,
  title={Dinov2: Learning robust visual features without supervision},
  author={Oquab, Maxime and Darcet, Timoth{\'e}e and Moutakanni, Th{\'e}o and Vo, Huy and Szafraniec, Marc and Khalidov, Vasil and Fernandez, Pierre and Haziza, Daniel and Massa, Francisco and El-Nouby, Alaaeldin and others},
  journal={arXiv preprint arXiv:2304.07193},
  year={2023}
}

@article{simeoni2025dinov3,
  title={Dinov3},
  author={Sim{\'e}oni, Oriane and Vo, Huy V and Seitzer, Maximilian and Baldassarre, Federico and Oquab, Maxime and Jose, Cijo and Khalidov, Vasil and Szafraniec, Marc and Yi, Seungeun and Ramamonjisoa, Micha{\"e}l and others},
  journal={arXiv preprint arXiv:2508.10104},
  year={2025}
}

@article{maes2026leworldmodel,
  title={Leworldmodel: Stable end-to-end joint-embedding predictive architecture from pixels},
  author={Maes, Lucas and Lidec, Quentin Le and Scieur, Damien and LeCun, Yann and Balestriero, Randall},
  journal={arXiv preprint arXiv:2603.19312},
  year={2026}
}

@article{kuang2026lpwm,
  title={LpWM: A Case for Sparse Representations in World Models},
  author={Kuang, Yilun and Dagade, Yash and Lidec, Quentin Le and Maes, Lucas and Balestriero, Randall and LeCun, Yann},
  journal={arXiv preprint arXiv:2608.22764},
  year={2026}
}

@article{kuang2026rectified,
  title={Rectified LpJEPA: Joint-Embedding Predictive Architectures with Sparse and Maximum-Entropy Representations},
  author={Kuang, Yilun and Dagade, Yash and Rudner, Tim GJ and Balestriero, Randall and LeCun, Yann},
  journal={arXiv preprint arXiv:2602.01456},
  year={2026}
}

@article{balestriero2025lejepa,
  title={Lejepa: Provable and scalable self-supervised learning without the heuristics},
  author={Balestriero, Randall and LeCun, Yann},
  journal={arXiv preprint arXiv:2511.08544},
  year={2025}
}

@article{wu2026visreg,
  title={VISReg: Variance-Invariance-Sketching Regularization for JEPA training},
  author={Wu, Haiyu and Balestriero, Randall and Levine, Morgan},
  journal={arXiv preprint arXiv:2606.02572},
  year={2026}
}

@inproceedings{schmidt2024learning,
  title={Learning to act without actions},
  author={Schmidt, Dominik and Jiang, Minqi},
  booktitle={International Conference on Learning Representations},
  volume={2024},
  pages={9379--9395},
  year={2024}
}

@inproceedings{ye2025latent,
  title={Latent action pretraining from videos},
  author={Ye, Seonghyeon and Jang, Joel and Jeon, Byeongguk and Joo, Se June and Yang, Jianwei and Peng, Baolin and Mandlekar, Ajay and Tan, Reuben and Chao, Yu-Wei and Lin, Bill Yuchen and others},
  booktitle={International Conference on Learning Representations},
  volume={2025},
  pages={28213--28239},
  year={2025}
}

@inproceedings{garrido2026learning,
  title={Learning latent action world models in the wild},
  author={Garrido, Quentin and Nagarajan, Tushar and Terver, Basile and Ballas, Nicolas and LeCun, Yann and Rabbat, Michael},
  booktitle={Forty-third International Conference on Machine Learning},
  year={2026}
}

@inproceedings{hafner2019learning,
  title={Learning latent dynamics for planning from pixels},
  author={Hafner, Danijar and Lillicrap, Timothy and Fischer, Ian and Villegas, Ruben and Ha, David and Lee, Honglak and Davidson, James},
  booktitle={International conference on machine learning},
  pages={2555--2565},
  year={2019},
  organization={PMLR}
}

@article{hafner2019dream,
  title={Dream to control: Learning behaviors by latent imagination},
  author={Hafner, Danijar and Lillicrap, Timothy and Ba, Jimmy and Norouzi, Mohammad},
  journal={arXiv preprint arXiv:1912.01603},
  year={2019}
}

@article{hafner2020mastering,
  title={Mastering atari with discrete world models},
  author={Hafner, Danijar and Lillicrap, Timothy and Norouzi, Mohammad and Ba, Jimmy},
  journal={arXiv preprint arXiv:2010.02193},
  year={2020}
}

@article{hafner2023mastering,
  title={Mastering diverse domains through world models},
  author={Hafner, Danijar and Pasukonis, Jurgis and Ba, Jimmy and Lillicrap, Timothy},
  journal={arXiv preprint arXiv:2301.04104},
  year={2023}
}

@article{chen2025worldprediction,
  title={Worldprediction: A benchmark for high-level world modeling and long-horizon procedural planning},
  author={Chen, Delong and Chung, Willy and Bang, Yejin and Ji, Ziwei and Fung, Pascale},
  journal={arXiv preprint arXiv:2506.04363},
  year={2025}
}

@article{zhang2026h,
  title={H-JEPA: End-to-End Learning of Hierarchical World Models for Visual Planning},
  author={Zhang, Wancong and Terver, Basile and Rabbat, Michael and LeCun, Yann and Balestriero, Randall},
  journal={arXiv preprint arXiv:2610.06805},
  year={2026}
}

@article{chen2026action100m,
  title={Action100m: A large-scale video action dataset},
  author={Chen, Delong and Kasarla, Tejaswi and Bang, Yejin and Shukor, Mustafa and Chung, Willy and Yu, Jade and Bolourchi, Allen and Moutakanni, Theo and Fung, Pascale},
  journal={arXiv preprint arXiv:2601.10592},
  year={2026}
}

@inproceedings{miech2019howto100m,
  title={Howto100m: Learning a text-video embedding by watching hundred million narrated video clips},
  author={Miech, Antoine and Zhukov, Dimitri and Alayrac, Jean-Baptiste and Tapaswi, Makarand and Laptev, Ivan and Sivic, Josef},
  booktitle={2019 IEEE/CVF International Conference on Computer Vision (ICCV)},
  pages={2630--2640},
  year={2019},
  organization={IEEE}
}

@article{tran2026egoexo,
  title={EgoExo-WM: Unlocking Exo Video for Ego World Models},
  author={Tran, Danny and Mart{\'\i}n-Mart{\'\i}n, Roberto and Grauman, Kristen},
  journal={arXiv preprint arXiv:2605.15477},
  year={2026}
}

@article{bolya2026perception,
  title={Perception encoder: The best visual embeddings are not at the output of the network},
  author={Bolya, Daniel and Huang, Po-Yao and Sun, Peize and Cho, Jang Hyun and Madotto, Andrea and Wei, Chen and Ma, Tengyu and Zhi, Jiale and Rajasegaran, Jathushan and Bangalath, Hanoona and others},
  journal={Advances in Neural Information Processing Systems},
  volume={38},
  pages={60884--60937},
  year={2026}
}

@inproceedings{niu2024schema,
  title={Schema: State changes matter for procedure planning in instructional videos},
  author={Niu, Yulei and Guo, Wenliang and Chen, Long and Lin, Xudong and Chang, Shih-Fu},
  booktitle={International Conference on Learning Representations},
  volume={2024},
  pages={27656--27675},
  year={2024}
}

@article{chen2023llm,
  title={Llm-state: Open world state representation for long-horizon task planning with large language model},
  author={Chen, Siwei and Xiao, Anxing and Hsu, David},
  journal={arXiv preprint arXiv:2311.17406},
  year={2023}
}

@article{wang2026vagen,
  title={Vagen: Reinforcing world model reasoning for multi-turn vlm agents},
  author={Wang, Kangrui and Zhang, Pingyue and Wang, Zihan and Gao, Yaning and Li, Linjie and Wang, Qineng and Chen, Hanyang and Lu, Yiping and Yang, Zhengyuan and Wang, Lijuan and others},
  journal={Advances in Neural Information Processing Systems},
  volume={38},
  pages={172871--172933},
  year={2026}
}

@article{zhang2026hierarchical,
  title={Hierarchical planning with latent world models},
  author={Zhang, Wancong and Terver, Basile and Zholus, Artem and Chitnis, Soham and Sutaria, Harsh and Assran, Mido and Balestriero, Randall and Bar, Amir and Bardes, Adrien and LeCun, Yann and others},
  journal={arXiv preprint arXiv:2604.03208},
  year={2026}
}

@article{wen2026provia,
  title={PROVIA: Procedure State Tracking for Online Mistake Detection in Egocentric Videos},
  author={Wen, Di and Yang, Kailun and Weissert, Jimmy and Scherrer, Luc Maria and Z{\"o}llner, Cedric and Liu, Ruiping and Chen, Yufan and Wei, Jiale and Zheng, Junwei and Peng, Kunyu},
  journal={arXiv preprint arXiv:2609.20638},
  year={2026}
}

@inproceedings{tang2019coin,
  title={Coin: A large-scale dataset for comprehensive instructional video analysis},
  author={Tang, Yansong and Ding, Dajun and Rao, Yongming and Zheng, Yu and Zhang, Danyang and Zhao, Lili and Lu, Jiwen and Zhou, Jie},
  booktitle={2019 IEEE/CVF Conference on Computer Vision and Pattern Recognition (CVPR)},
  pages={1207--1216},
  year={2019},
  organization={IEEE}
}

@inproceedings{zhukov2019cross,
  title={Cross-task weakly supervised learning from instructional videos},
  author={Zhukov, Dimitri and Alayrac, Jean-Baptiste and Cinbis, Ramazan Gokberk and Fouhey, David and Laptev, Ivan and Sivic, Josef},
  booktitle={2019 IEEE/CVF Conference on Computer Vision and Pattern Recognition (CVPR)},
  pages={3532--3540},
  year={2019},
  organization={IEEE}
}

@inproceedings{sarfraz2021temporally,
  title={Temporally-weighted hierarchical clustering for unsupervised action segmentation},
  author={Sarfraz, Saquib and Murray, Naila and Sharma, Vivek and Diba, Ali and Van Gool, Luc and Stiefelhagen, Rainer},
  booktitle={Proceedings of the IEEE/CVF Conference on Computer Vision and Pattern Recognition},
  pages={11225--11234},
  year={2021}
}

@misc{qwen38,
    title = {{Qwen3.8-Max}: A New Bar for Coding and Cowork},
    url = {https://qwen.ai/blog?id=qwen3.8},
    author = {{Qwen Team}},
    month = {August},
    year = {2026}
}

@article{yan2026internvideo3,
  title={InternVideo3: Agentify Foundation Models with Multimodal Contextual Reasoning},
  author={Yan, Ziang and Xia, Sheng and Yu, Jiashuo and Wu, Yue and Jiang, Tianxiang and Li, Songze and Tian, Kanghui and Xu, Yicheng and He, Yinan and Chen, Kai and others},
  journal={arXiv preprint arXiv:2606.12195},
  year={2026}
}

@article{wang2025internvl3,
  title={Internvl3. 5: Advancing open-source multimodal models in versatility, reasoning, and efficiency},
  author={Wang, Weiyun and Gao, Zhangwei and Gu, Lixin and Pu, Hengjun and Cui, Long and Wei, Xingguang and Liu, Zhaoyang and Jing, Linglin and Ye, Shenglong and Shao, Jie and others},
  journal={arXiv preprint arXiv:2508.18265},
  year={2025}
}

@article{team2026gemma,
  title={Gemma 4 technical report},
  author={Team, Gemma and Abd, Sherif El and Aggarwal, Vaibhav and Algayres, Robin and Andreev, Alek and Bachem, Olivier and Ballantyne, Ian and Brick, Cormac and C{\u{a}}rbune, Victor and Casbon, Michelle and others},
  journal={arXiv preprint arXiv:2607.02770},
  year={2026}
}

@article{wu2024open,
  title={Open-event procedure planning in instructional videos},
  author={Wu, Yilu and Wang, Hanlin and Wang, Jing and Wang, Limin},
  journal={arXiv preprint arXiv:2407.05119},
  year={2024}
}

@inproceedings{chen2026vl,
  title={Vl-jepa: Joint embedding predictive architecture for vision-language},
  author={Chen, Delong and Shukor, Mustafa and Moutakanni, Theo and Chung, Willy and Yu, Lei and Kasarla, Tejaswi and Bolourchi, Allen and LeCun, Yann and Fung, Pascale},
  booktitle={International Conference on Learning Representations},
  volume={2026},
  pages={89791--89807},
  year={2026}
}

@inproceedings{flaborea2024prego,
  title={Prego: online mistake detection in procedural egocentric videos},
  author={Flaborea, Alessandro and Di Melendugno, Guido Maria D'Amely and Plini, Leonardo and Scofano, Luca and De Matteis, Edoardo and Furnari, Antonino and Farinella, Giovanni Maria and Galasso, Fabio},
  booktitle={2024 IEEE/CVF Conference on Computer Vision and Pattern Recognition (CVPR)},
  pages={18483--18492},
  year={2024},
  organization={IEEE}
}

@inproceedings{patsch2025mistsense,
  title={Mistsense: Versatile online detection of procedural and execution mistakes},
  author={Patsch, Constantin and Wu, Yuankai and Zakour, Marsil and Salihu, Driton and Steinbach, Eckehard},
  booktitle={2025 IEEE/CVF International Conference on Computer Vision (ICCV)},
  pages={14528--14537},
  year={2025},
  organization={IEEE}
}

@article{wen2026impact,
  title={IMPACT: A Dataset for Multi-Granularity Human Procedural Action Understanding in Industrial Assembly},
  author={Wen, Di and Zhong, Zeyun and Schneider, David and Zaremski, Manuel and Kunzmann, Linus and Shi, Yitian and Liu, Ruiping and Chen, Yufan and Zheng, Junwei and Li, Jiahang and others},
  journal={arXiv preprint arXiv:2604.10409},
  year={2026}
}

@article{peddi2024captaincook4d,
  title={Captaincook4d: A dataset for understanding errors in procedural activities},
  author={Peddi, Rohith and Arya, Shivvrat and Challa, Bharath and Pallapothula, Likhitha and Vyas, Akshay and Gouripeddi, Bhavya and Zhang, Qifan and Wang, Jikai and Komaragiri, Vasundhara and Ragan, Eric and others},
  journal={Advances in Neural Information Processing Systems},
  volume={37},
  pages={135626--135679},
  year={2024}
}

@inproceedings{wang2023holoassist,
  title={Holoassist: an egocentric human interaction dataset for interactive ai assistants in the real world},
  author={Wang, Xin and Kwon, Taein and Rad, Mahdi and Pan, Bowen and Chakraborty, Ishani and Andrist, Sean and Bohus, Dan and Feniello, Ashley and Tekin, Bugra and Frujeri, Felipe Vieira and others},
  booktitle={2023 IEEE/CVF International Conference on Computer Vision (ICCV)},
  pages={20213--20224},
  year={2023},
  organization={IEEE}
}

@inproceedings{grauman2024ego,
  title={Ego-exo4d: Understanding skilled human activity from first-and third-person perspectives},
  author={Grauman, Kristen and Westbury, Andrew and Torresani, Lorenzo and Kitani, Kris and Malik, Jitendra and Afouras, Triantafyllos and Ashutosh, Kumar and Baiyya, Vijay and Bansal, Siddhant and Boote, Bikram and others},
  booktitle={Proceedings of the IEEE/CVF conference on computer vision and pattern recognition},
  pages={19383--19400},
  year={2024}
}

@article{damen2022rescaling,
  title={Rescaling egocentric vision: Collection, pipeline and challenges for epic-kitchens-100},
  author={Damen, Dima and Doughty, Hazel and Farinella, Giovanni Maria and Furnari, Antonino and Kazakos, Evangelos and Ma, Jian and Moltisanti, Davide and Munro, Jonathan and Perrett, Toby and Price, Will and others},
  journal={International Journal of Computer Vision},
  volume={130},
  number={1},
  pages={33--55},
  year={2022},
  publisher={Springer}
}

@inproceedings{ben2021ikea,
  title={The ikea asm dataset: Understanding people assembling furniture through actions, objects and pose},
  author={Ben-Shabat, Yizhak and Yu, Xin and Saleh, Fatemeh and Campbell, Dylan and Rodriguez-Opazo, Cristian and Li, Hongdong and Gould, Stephen},
  booktitle={2021 IEEE Winter Conference on Applications of Computer Vision (WACV)},
  pages={846--858},
  year={2021},
  organization={IEEE}
}

@inproceedings{chang2020procedure,
  title={Procedure planning in instructional videos},
  author={Chang, Chien-Yi and Huang, De-An and Xu, Danfei and Adeli, Ehsan and Fei-Fei, Li and Niebles, Juan Carlos},
  booktitle={European Conference on Computer Vision},
  pages={334--350},
  year={2020},
  organization={Springer}
}

@inproceedings{patel2023pretrained,
  title={Pretrained language models as visual planners for human assistance},
  author={Patel, Dhruvesh and Eghbalzadeh, Hamid and Kamra, Nitin and Iuzzolino, Michael Louis and Jain, Unnat and Desai, Ruta},
  booktitle={2023 IEEE/CVF International Conference on Computer Vision (ICCV)},
  pages={15256--15268},
  year={2023},
  organization={IEEE}
}

@misc{seminara2026recipeproceduralplanninggrounding,
      title={RECIPE: Procedural Planning via Grounding in Instructional Video}, 
      author={Luigi Seminara and Antonino Furnari and Lorenzo Torresani},
      year={2026},
      eprint={2605.19976},
      archivePrefix={arXiv},
      primaryClass={cs.CV},
      url={https://arxiv.org/abs/2605.19976}, 
}

@inproceedings{wang2023pdpp,
  title={Pdpp: Projected diffusion for procedure planning in instructional videos},
  author={Wang, Hanlin and Wu, Yilu and Guo, Sheng and Wang, Limin},
  booktitle={Proceedings of the IEEE/CVF Conference on Computer Vision and Pattern Recognition},
  pages={14836--14845},
  year={2023}
}

@article{seminara2026viterbiplannet,
  title={ViterbiPlanNet: Injecting Procedural Knowledge via Differentiable Viterbi for Planning in Instructional Videos},
  author={Seminara, Luigi and Moltisanti, Davide and Furnari, Antonino},
  journal={arXiv preprint arXiv:2603.04265},
  year={2026}
}

@inproceedings{nagasinghe2024not,
  title={Why not use your textbook? knowledge-enhanced procedure planning of instructional videos},
  author={Nagasinghe, Kumaranage Ravindu Yasas and Zhou, Honglu and Gunawardhana, Malitha and Min, Martin Renqiang and Harari, Daniel and Khan, Muhammad Haris},
  booktitle={2024 IEEE/CVF Conference on Computer Vision and Pattern Recognition (CVPR)},
  pages={18816--18826},
  year={2024},
  organization={IEEE}
}

@article{mao2023action,
  title={Action dynamics task graphs for learning plannable representations of procedural tasks},
  author={Mao, Weichao and Desai, Ruta and Iuzzolino, Michael Louis and Kamra, Nitin},
  journal={arXiv preprint arXiv:2302.05330},
  year={2023}
}

@article{plini2025ti,
  title={Ti-prego: Chain of thought and in-context learning for online mistake detection in procedural egocentric videos},
  author={Plini, Leonardo and Scofano, Luca and De Matteis, Edoardo and di Melendugno, Guido Maria D’Amely and Flaborea, Alessandro and Sanchietti, Andrea and Farinella, Giovanni Maria and Galasso, Fabio and Furnari, Antonino},
  journal={Computer Vision and Image Understanding},
  pages={104613},
  year={2025},
  publisher={Elsevier}
}

@article{seminara2024differentiable,
  title={Differentiable task graph learning: Procedural activity representation and online mistake detection from egocentric videos},
  author={Seminara, Luigi and Farinella, Giovanni Maria and Furnari, Antonino},
  journal={arXiv preprint arXiv:2406.01486},
  year={2024}
}

@inproceedings{lee2026axg,
  title={AXG-Reasoner: Error Detection and Explanation in Long Task Videos with Vision-Language Models},
  author={Lee, Shih-Po and Elhamifar, Ehsan},
  booktitle={Proceedings of the IEEE/CVF Conference on Computer Vision and Pattern Recognition},
  pages={3421--3431},
  year={2026}
}

@misc{majumder2026mistexitlearningexitearly,
      title={MistExit: Learning to Exit for Early Mistake Detection in Procedural Videos}, 
      author={Sagnik Majumder and Anish Nethi and Ziad Al-Halah and Kristen Grauman},
      year={2026},
      eprint={2603.14252},
      archivePrefix={arXiv},
      primaryClass={cs.CV},
      url={https://arxiv.org/abs/2603.14252}, 
}

@article{li2026contrastive,
  title={Contrastive World Models},
  author={Li, Bonnie},
  journal={arXiv preprint arXiv:2609.22175},
  year={2026}
}

@inproceedings{luo2024vision,
  title={Vision-language models for robot success detection},
  author={Luo, Fiona},
  booktitle={Proceedings of the AAAI Conference on Artificial Intelligence},
  volume={38},
  number={21},
  pages={23750--23752},
  year={2024}
}

@article{pacaud2025guardian,
  title={Guardian: Detecting robotic planning and execution errors with vision-language models},
  author={Pacaud, Paul and Garcia, Ricardo and Chen, Shizhe and Schmid, Cordelia},
  year={2025}
}

@article{ma2026adaptive,
  title={Adaptive Task Planning for Long-Horizon Robotic Manipulation Based on Video Priors and Dynamic Scene Graphs},
  author={Ma, Guanghui and Guo, Jiahui and Tang, Xinhua and Zhou, Huaidong and Rong, Yongfeng},
  journal={Sensors},
  volume={26},
  number={17},
  pages={5595},
  year={2026},
  publisher={MDPI}
}

@article{liu2026wla,
  title={{WLA}$^3$: World Latent Action Modeling for Semantics, Dynamics, and Kinematics},
  author={Liu, Peidong and Xiang, Zhiyuan and Li, Mingyang and Li, Wenhao and Zhang, Jiale and Sun, Jiahao and Li, Jiawei},
  journal={arXiv preprint arXiv:2609.15870},
  year={2026}
}

@inproceedings{schoonbeek2024industreal,
  title={Industreal: A dataset for procedure step recognition handling execution errors in egocentric videos in an industrial-like setting},
  author={Schoonbeek, Tim J and Houben, Tim and Onvlee, Hans and Van der Sommen, Fons and others},
  booktitle={Proceedings of the IEEE/CVF Winter Conference on Applications of Computer Vision},
  pages={4365--4374},
  year={2024}
}

@misc{nvidia2025cosmospredict2,
  title={Cosmos-Predict2: World Simulation Model for Physical AI},
  author={NVIDIA},
  url={https://github.com/nvidia-cosmos/cosmos-predict2},
  year={2025}
}

@article{hacohen2024ltx,
  title={Ltx-video: Realtime video latent diffusion},
  author={HaCohen, Yoav and Chiprut, Nisan and Brazowski, Benny and Shalem, Daniel and Moshe, Dudu and Richardson, Eitan and Levin, Eran and Shiran, Guy and Zabari, Nir and Gordon, Ori and others},
  journal={arXiv preprint arXiv:2501.00103},
  year={2024}
}

@article{vaswani2017attention,
  title={Attention is all you need},
  author={Vaswani, Ashish and Shazeer, Noam and Parmar, Niki and Uszkoreit, Jakob and Jones, Llion and Gomez, Aidan N and Kaiser, {\L}ukasz and Polosukhin, Illia},
  journal={Advances in neural information processing systems},
  volume={30},
  year={2017}
}

@inproceedings{xu2021videoclip,
  title={Videoclip: Contrastive pre-training for zero-shot video-text understanding},
  author={Xu, Hu and Ghosh, Gargi and Huang, Po-Yao and Okhonko, Dmytro and Aghajanyan, Armen and Metze, Florian and Zettlemoyer, Luke and Feichtenhofer, Christoph},
  booktitle={Proceedings of the 2021 conference on empirical methods in natural language processing},
  pages={6787--6800},
  year={2021}
}
}

\clearpage
\setcounter{page}{1}
\maketitlesupplementary
\appendix


This supplement is organized as follows. Sec.~\ref{sec:supp_impl} details the training data, including the physical-action filter and the language actions and states, as well as the architecture, objectives and optimization. Sec.~\ref{sec:supp_bench} describes how \ourevaldatasetspace is constructed, how its language goals are generated, its statistics and how leakage is prevented. Sec.~\ref{sec:supp_omd} gives the online mistake detection setup and finetuning. Sec.~\ref{sec:supp_exp} analyzes planning accuracy by plan length, and Sec.~\ref{sec:supp_qual} shows qualitative examples of training sequences, \ourevaldatasetspace and WP-PP questions, and mistake detection on each dataset. The \href{https://vision.cs.utexas.edu/projects/PAST-WM/}{project page} gives further visualizations.

\section{Implementation Details}
\label{sec:supp_impl}

\subsection{Training Data Preparation}
\label{sec:supp_data}

\paragraph{Clips.}
We use Action100M's~\citep{chen2026action100m} hierarchical segmentation and keep, per video, the deepest captioned level (nominally 4--15\,s). Videos are split 80/20 into train and validation; we downloaded 69,193 of the 94,964 training videos (3.57M of 4.87M clips).

\vspace{-1.25em}
\paragraph{Physical-action filter.}
Following VLWM~\citep{chen2025planning}, Qwen3.8-27B~\citep{qwen38} 
reads each video's clips as text (captions, segment summaries, timestamps; chunks of 220 clips with 10 clips of context) and labels each clip with a physical-change flag, a category and a reason (Fig.~\ref{fig:supp_filter_prompt}). We keep clips with a physical change, including waiting steps such as baking, or with low model confidence, and drop videos that fail labelling. This keeps 74.9\% of clips (2.67M of 3.57M); most removed clips are talking to the camera (45\%), title or static shots (23\%) or presenting an object (15\%). We then drop the 29,202 videos without 25 consecutive kept clips.

\vspace{-1.25em}
\paragraph{Statistics.}
The filtered training set has 39,991 videos, 2.26M clips (4,243\,h; 4--15\,s, median 5.9\,s) and 1.30M sequences of 25 consecutive kept clips (stride 1); 7.25\% of transitions bridge a removed clip. A video has a median of 46 kept clips (5.2\,min).

\begin{figure*}[t]
\centering
\includegraphics[width=\textwidth]{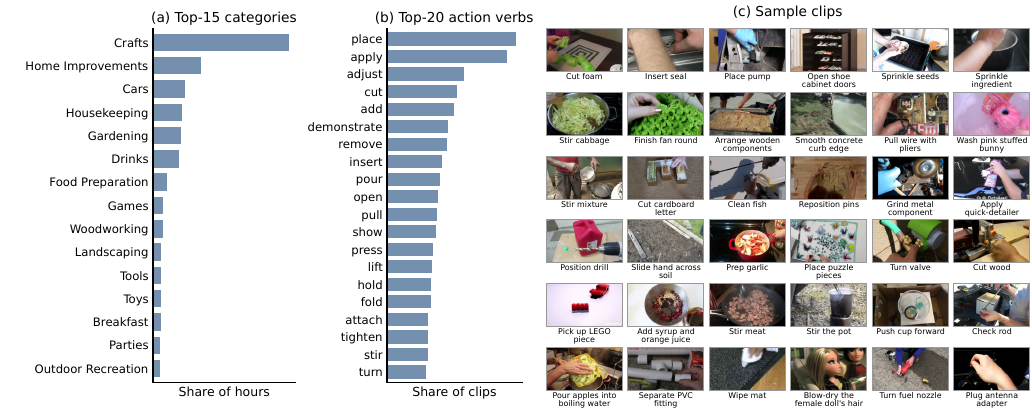}
\caption{Training data. (a) Top-15 largest categories. (b) Top-15 most common action verbs. (c) Sample clips from the categories in (a), each with its brief caption.}
\label{fig:supp_train_stats}
\vspace{-1.75em}
\end{figure*}

The videos span 19 categories, 139 subcategories and 14,220 tasks, led by Hobbies and Crafts (36.0\% of hours), Home and Garden (25.6\%), Food and Entertaining (15.1\%) and Cars (9.2\%); their 1.06M distinct action captions start with 5,387 verbs, the top 118 covering 80\% of clips (Fig.~\ref{fig:supp_train_stats}). Figs.~\ref{fig:supp_seq_frittata}--\ref{fig:supp_seq_gift} show five training sequences.

\vspace{-1.25em}
\paragraph{Language actions and language states.}
Action100M has detailed and brief language captions and we use either randomly. Language states $s^{\mathrm{lang}}_i$ are generated recurrently on kept clips by Qwen3.8-27B from text alone (FP8, no thinking, greedy, $\leq$160 tokens). Given its previous output and the brief summaries of $c_{i-1}$ and $c_i$ (Fig.~\ref{fig:supp_state_prompt}), it writes a state of $\leq$45 words and up to three persistent facts. Only the state is embedded as $s^{\mathrm{lang}}_i$; the facts are carried to the next clip (Fig.~\ref{fig:supp_state_example}).

\begin{figure}[b]
\centering
\scriptsize
\begin{tabular}{@{}p{0.45\columnwidth}p{0.49\columnwidth}@{}}
\toprule
Clip summary (input) & Language state $s^{\mathrm{lang}}_i$ (output) \\
\midrule
The host shells the kernels from fresh corn and pours them into a pot. &
The host is preparing corn soup. Fresh corn kernels have been shelled from the cob and poured into a pot. \\
\addlinespace
The host seasons the simmering chowder with thyme and pepper. &
The pot contains a simmering chowder mixture of corn kernels, diced potatoes, chopped white onions, melted vegan butter, and crushed rosemary. The soup has been seasoned with thyme and pepper. \\
\addlinespace
The cook covers the pot of creamy soup with its lid. &
The pot contains a simmering chowder mixture of corn, potatoes, onions, and dairy alternatives, seasoned with herbs and pepper. The pot is now covered with its lid. \\
\bottomrule
\end{tabular}
\caption{Language states for clips 6, 9 and 11 of Action100M video \texttt{GUYB\_ywBD\_g}, which makes a corn and potato chowder. The later clips show only seasoning and the lid, yet the state keeps every ingredient added earlier, grouped more coarsely as the list grows.}
\label{fig:supp_state_example}
\end{figure}

\subsection{Model Architecture}
\label{sec:supp_arch}

Table~\ref{tab:supp_arch} lists the modules.
\begin{itemize}[leftmargin=*]
\item \textbf{Frozen encoder $E^{(1)}$.} PE-Core-G14-448~\citep{bolya2026perception}, per-frame features give $e_i\in\mathbb{R}^{8\times1280}$.
\item \textbf{State encoder $E^{(2)}_\theta$.} Causal over clips, with rotary embeddings over clip time; a per-clip memory token attends to the 8 frame tokens and yields $s_i\in\mathbb{R}^{1280}$.
\item \textbf{IDM.} A transformer over the 8 frame features of $c_{t+1}$ that outputs a 16-d latent action (sparse VCM~\citep{garrido2026learning}), projected to 1280-d by a 2-layer MLP.
\item \textbf{Fuser $\mathcal{F}_\eta$.} Two self-attention blocks over language and latent action tokens; uncaptioned transitions use the latent branch.
\item \textbf{Dynamics $D_\phi$.} A transformer on state and action tokens that predicts the absolute next state.
\item \textbf{Goal predictor $G_\psi$.} A transformer on the context state and the pooled goal text token.
\item \textbf{Projections.} $P$ is linear (1280$\to$256); $P_{\mathrm{lang}}$ has 2 layers; goal text has its own projection; SIGReg uses an MLP projector~\citep{maes2026leworldmodel}.
\end{itemize}

\begin{table}[t]
\centering
\footnotesize
\setlength{\tabcolsep}{3pt}
\resizebox{\columnwidth}{!}{%
\begin{tabular}{lccr}
\toprule
Module & Layers & Width / heads / MLP & Params \\
\midrule
$E^{(1)}$ (PE-G, frozen) & -- & 1280-d output & (1.9B) \\
$E^{(2)}_\theta$ state encoder & 4 & 1280 / 8 / 5120 & 83.6M \\
IDM & 2 & 1280 / 8 / 5120 & 42.7M \\
$\mathcal{F}_\eta$ fuser & 2 & -- / 8 / 2048 & 25.3M \\
$D_\phi$ dynamics & 4 & 1280 / 8 / 5120 & 118.1M \\
$G_\psi$ goal predictor & 4 & 1280 / 8 / 5120 & 85.4M \\
SIGReg projector & 2 & 1280$\to$5120$\to$1280 & 13.1M \\
Other projections ($P$, $P_{\mathrm{lang}}$, latent) & -- & -- & $\sim$10M \\
\midrule
\textbf{Total trainable} & & & \textbf{378M} \\
\bottomrule
\end{tabular}%
}
\caption{\textbf{\ourmethodspace architecture.} RMSNorm is used throughout; $D_\phi$ uses dropout 0.1.}
\label{tab:supp_arch}
\vspace{-1.75em}
\end{table}

\subsection{Training Objectives}
\label{sec:supp_obj}

We train with
\begin{equation}
\mathcal{L} = \mathcal{L}_{\mathrm{step}} + \mathcal{L}_{\mathrm{roll}} + \mathcal{L}_{\mathrm{act}} + \mathcal{L}_{\mathrm{lang}} + \mathcal{L}_{\mathrm{goal}} + \mathcal{L}_{\mathrm{VCM}} + 0.1\,\mathcal{L}_{\mathrm{SIGReg}},
\end{equation}
where $\mathcal{L}_{\mathrm{act}}=\frac{1}{2}(\mathcal{L}_{\mathrm{single}}+\mathcal{L}_{\mathrm{seq}})$ (Sec.~\ref{sec:wm}). Settings:
\begin{itemize}[leftmargin=*]
\item \textbf{$\mathcal{L}_{\mathrm{step}}$.} 8 starts per window, gaps of 1--8 clips.
\textbf{$\mathcal{L}_{\mathrm{roll}}$.} 4 starts per window, normalized per window; $H$ sampled uniformly from $\{3,\ldots,10\}$.
\item \textbf{$\mathcal{L}_{\mathrm{single}}$.} $\tau{=}0.05$, 4 timesteps per window; the 8 negatives are other windows' actions at the same timestep.
\item \textbf{$\mathcal{L}_{\mathrm{seq}}$.} $\tau{=}0.05$; $K{=}4$ horizons in $[4,16]$, at least 2 apart, with $M{=}4$ corruptions each. A corruption masks 30--50\% of positions, filling about half with a derangement of the true actions and the rest with same-video actions within 5 positions; it never equals the true sequence.
\item \textbf{$\mathcal{L}_{\mathrm{lang}}$.} $\tau{=}0.1$; 4 same-video negatives (other rollout steps) and 4 cross-video negatives.
\item \textbf{$\mathcal{L}_{\mathrm{goal}}$.} 12 goal steps per window, without replacement, always including the last.
\item \textbf{$\mathcal{L}_{\mathrm{VCM}}$.} Sparse VCM~\citep{garrido2026learning} on the latent action ($\lambda_{\ell_1}{=}0.01$, $\lambda_{\ell_2}{=}1$, $\lambda_{\mathrm{var}}{=}0.1$, $\lambda_{\mathrm{cov}}{=}0.001$, $\lambda_{\mathrm{mean}}{=}0.1$); the KL weight $\beta$ is $10^{-6}$ for 5k steps, then ramps linearly to $10^{-4}$ over 2.5k.
\item \textbf{$\mathcal{L}_{\mathrm{SIGReg}}$.} SIGReg~\citep{balestriero2025lejepa} with 1024 projections and 17 knots.
\end{itemize}

\vspace{-1.25em}
\paragraph{Semantically matched positives.}
A clip from another video is a donor for $(s_t,a_t,s_{t+1})$ if it has the same brief caption and a detailed-caption cosine similarity $\geq$0.85 (up to 25 donors per clip). For transitions with a donor, with probability 0.25 the $\mathcal{L}_{\mathrm{single}}$ positive becomes $D_\phi(s_t,\tilde{a}_t)$, where $\tilde{a}_t=\mathcal{F}_\eta(a_t^{\mathrm{lang}},\mathrm{IDM}(\tilde{v}))$ fuses the recipient's caption with the latent action of a random donor clip $\tilde{v}$ on the same branch as $a_t$ (so $\tilde{a}_t=a_t$ on the language-only branch). Anchors, negatives and $\mathcal{L}_{\mathrm{seq}}$ are unchanged.

\subsection{Optimization and Training}
\label{sec:supp_optim}
As in LeWorldModel~\citep{maes2026leworldmodel}, we use AdamW (lr $5\mathrm{e}{-5}$, weight decay $10^{-3}$, clipping 1.0), 1\% linear warmup then cosine decay to 0, and bf16. We train for 30k iterations on batches of 128 sequences of 25 clips. Evaluations use an EMA of the weights (decay 0.9999 with warmup, updated every 32 steps). We report the final 30k-step checkpoint.

\section{\ourevaldataset{} Details}
\label{sec:supp_bench}

\subsection{Benchmark Construction}
\label{sec:supp_bench_construct}

\paragraph{Graphs and windows.}
We use the CaptainCook4D~\citep{peddi2024captaincook4d} recipe graphs with direct edges only. A question is a window of 5--7 consecutive steps after 3 context steps (2 if unavailable); its constraints are window edges not already satisfied by earlier steps. 
Window starts are spaced out, with at most 5 questions per recording and letters shuffled with a fixed seed. 507 questions come from error-free windows with a valid filmed order; 8 come from recordings with an annotated order error, whose invalid filmed order may appear as a negative.

\vspace{-1.25em}
\paragraph{Positive.}
We measure how far apart two orderings are by the number of swaps of neighbouring steps that turns one into the other. The positive is the graph-valid ordering closest to the filmed order that is at least 3 swaps away.

\vspace{-1.25em}
\paragraph{Negatives.}
Each negative violates exactly one window edge, is at most 2 swaps from the filmed order%
, and differs from the positive and the other negatives. We take the closest first, preferring three distinct violated edges; all 1,545 were re-checked.


\subsection{Language Goal Generation}
\label{sec:supp_goal_gen}
Qwen3.8-27B writes each goal in two stages with schema-guided JSON:
\begin{enumerate}[leftmargin=*]
\item \textbf{Final state}. From the context and positive step names, it describes the final state in one sentence of 8--25 words, without labels, candidate or video words, or the plan.
\item \textbf{Rewrite}. It rewrites this as one clause of 8--18 words about the final object state, with at most one conjunction and no action verbs, counts, ordinals, repetition or sequencing words (\emph{then, after, before, first, finally, next}). Failed length, sequencing or count checks trigger up to 4 retries.
\end{enumerate}
Final goals have 8--18 words (median 14). Examples (stage 1 $\to$ 2):
\begin{itemize}[leftmargin=*]
\item ``A bowl contains whisked curd mixed with chopped cucumber, cumin, chaat masala, and red chilli powder.'' $\to$ ``The bowl is full of smooth curd, cucumber pieces, cumin, chaat masala, and red chilli powder.''
\item ``Mushrooms are sliced and cooking in a hot skillet with olive oil, accompanied by minced garlic and chopped shallot.'' $\to$ ``Sliced mushrooms are in a hot skillet with olive oil, minced garlic, and chopped shallot.''
\end{itemize}
Figs.~\ref{fig:supp_cc4d_00455}--\ref{fig:supp_cc4d_00110} show the final goals of five more questions.

\subsection{Benchmark Statistics}
\label{sec:supp_bench_stats}
Table~\ref{tab:supp_bench_stats} summarizes the benchmark statistics; validation/test is a random per-question split with a fixed seed. 

\begin{table}[t]
\centering
\footnotesize
\setlength{\tabcolsep}{4pt}
\resizebox{\columnwidth}{!}{%
\begin{tabular}{lrrr}
\toprule
 & All & Val & Test \\
\midrule
Questions & 515 & 103 & 412 \\
Recordings & 159 & 74 & 151 \\
Recipes & 24 & 22 & 23 \\
Order-error questions & 8 & 2 & 6 \\
Context length 2 / 3 & 132 / 383 & 27 / 76 & 105 / 307 \\
Plan length 5 / 6 / 7 & 66 / 76 / 373 & 14 / 20 / 69 & 52 / 56 / 304 \\
Avg.\ context clip length (s) & 29.9 & 31.8 & 29.4 \\
Avg.\ plan clip length (s) & 53.3 & 53.6 & 53.2 \\
\bottomrule
\end{tabular}%
}
\caption{\textbf{\ourevaldatasetspace statistics.} Context clips show the middle half of each annotated step (59.8\,s on average); plan clips are full donor steps.}
\label{tab:supp_bench_stats}
\vspace{-1.75em}
\end{table}

\subsection{Leakage Prevention}
\label{sec:supp_bench_video}
Following WorldPrediction~\citep{chen2025worldprediction}, we represent each step to plan with a clip from another recording: we sample, with a fixed seed, one of the 5 error-free donor clips ($\geq$1\,s) from other recordings of the recipe closest in duration to the original step. A step uses the same donor in all four candidates (3,397 donors in total), so candidates differ only in order.

\section{Online Mistake Detection Details}
\label{sec:supp_omd}

\subsection{Evaluation Setup}
\label{sec:supp_omd_setup}

\paragraph{Data.}
We use PROVIA's~\citep{wen2026provia} splits and references (mistake-free training recordings) for all four datasets. Train and validation examples come from PROVIA's observer outputs, test examples from its annotation-free test queries.

\vspace{-1.25em}
\paragraph{Causal step boundaries.}
We use the step boundaries of PROVIA's frozen observer.

\vspace{-1.25em}
\paragraph{Scoring.}
PROVIA's assignment maps clips to annotated steps; a step scores the maximum $p_t$ over its clips (0 if it has none, as in PROVIA).

\subsection{Finetuning Details}
\label{sec:supp_omd_ft}

\paragraph{Model.}
PE-G stays frozen during finetuning.

\vspace{-1.25em}
\paragraph{Losses.}
\begin{itemize}[leftmargin=*]
\item $\mathcal{L}_{\mathrm{BCE}}$ weights mistakes by the training split's correct-to-mistake ratio (CaptainCook4D 2.3, IndustReal 12.8, HoloAssist 13.5, IMPACT-ego 9.3) and corrects for each clip's sampling rate (batch-normalized). 
\item $\mathcal{L}_{\mathrm{NCE}}$ is a multi-positive InfoNCE ($\tau{=}0.1$, cosine) on $g(s_t-\mu_0)$, with $g(x)=x+W_2\,\mathrm{GELU}(W_1\,\mathrm{LN}(x))$ (hidden size 1024, $W_2$ zero-initialized) and $\mu_0$ the mean frozen state of the reference clips. Anchors are correct clips; positives are correct clips of the same step from other recordings; negatives are that step's mistakes and clips of other steps of the task.
\item $\mathcal{L}_{\mathrm{pres}}=1-\cos(s_t,\bar{s}_t)$, with $\bar{s}_t$ from the frozen pretrained encoder.
\end{itemize}

\vspace{-1.25em}
\paragraph{Sampling and optimization.}
Each iteration samples two tasks, using all their training recordings on CaptainCook4D and otherwise 2 recordings per task with 96 clips each (at most 48 mistakes). We use AdamW with a constant learning rate of $10^{-4}$ and weight decay 0.01 for 1,200 iterations (9,600 on HoloAssist). Per seed, we keep the EMA checkpoint (decay up to 0.995) with the best validation AP, and report mean$\pm$SD over three seeds.

\section{Additional Experiments and Analyses}
\label{sec:supp_exp}

\begin{figure}[!ht]
\centering
\includegraphics[width=\columnwidth]{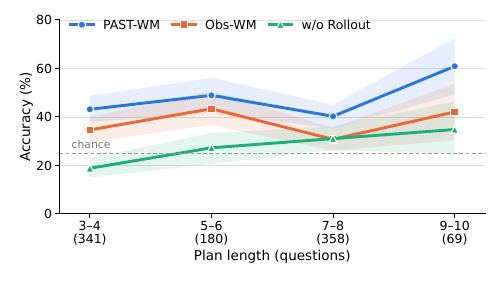}
\caption{\textbf{Accuracy vs.\ plan length}, pooling WP-PP (536) and \ourevaldatasetspace test (412) questions; question counts in parentheses. Shaded bands are 95\% bootstrap intervals; the dashed line is chance.}
\label{fig:supp_horizon}
\vspace{-1.75em}
\end{figure}

\paragraph{Performance Across Planning Horizons.}
Longer plans require reasoning about accumulated action consequences, including those no longer visible in the current observation. We examine how this affects planning accuracy in Fig.~\ref{fig:supp_horizon}, grouping WP-PP and \ourevaldatasetspace questions by plan length. \ourmethod{} consistently outperforms Obs-WM and w/o Rollout, with the largest gaps on the longest plans (9--10 steps): 19 points over Obs-WM (vs.\ 6--10 at shorter horizons) and 26 over w/o Rollout (vs.\ 9--24). These results highlight two complementary advantages of our approach. First, history-conditioned states preserve past action consequences that observation-based representations may lose. Second, multi-step supervision through $\mathcal{L}_{\mathrm{roll}}$ and $\mathcal{L}_{\mathrm{seq}}$ enables predictive dynamics over extended action sequences; without it, accuracy remains at 19--35\% across horizons. Together, these findings support our central motivation: learning persistent states through long-horizon prediction is particularly valuable when planning requires tracking accumulated state changes. Absolute accuracy also reflects the benchmark mix: 7--8 is mostly \ourevaldataset{} (304 of 358 questions), which causes the dip there, and 9--10 comes only from WP-PP.

\section{Qualitative Results}
\label{sec:supp_qual}

\subsection{Training Data}
\label{sec:supp_qual_data}
\begin{figure*}[tp]
\centering
\includegraphics[width=\textwidth]{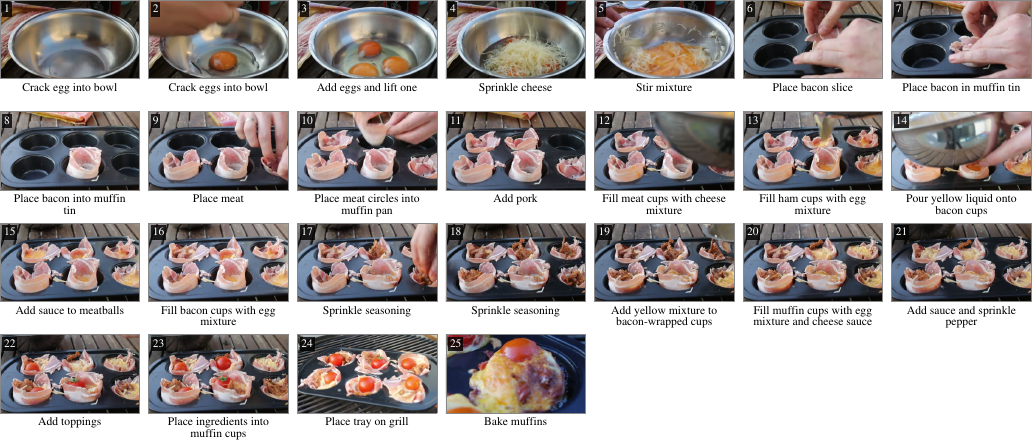}
\caption{\textbf{Training sequence: Make Mini Frittatas} (Food and Entertaining). The middle frame of each of the 25 clips with its brief caption (language action).}
\label{fig:supp_seq_frittata}
\end{figure*}

\begin{figure*}[tp]
\centering
\includegraphics[width=\textwidth]{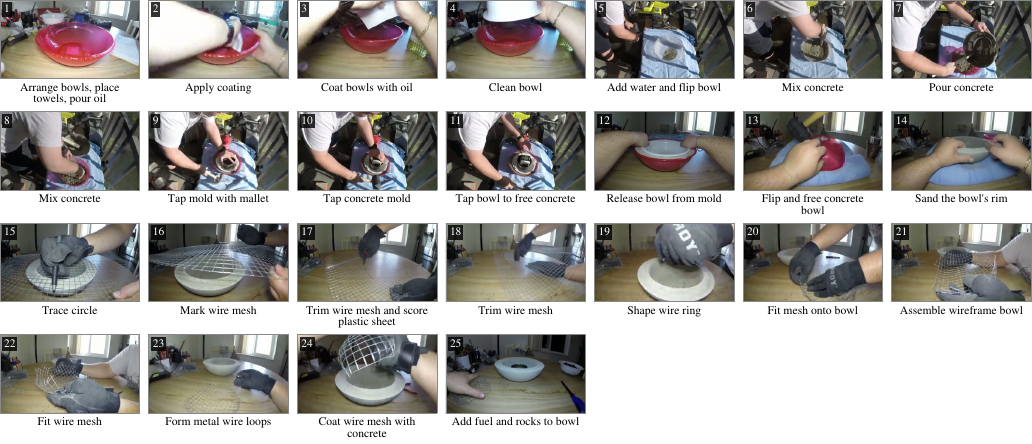}
\caption{\textbf{Training sequence: Make a Tabletop Fire Bowl} (Home and Garden), shown as in Fig.~\ref{fig:supp_seq_frittata}.}
\label{fig:supp_seq_firebowl}
\end{figure*}

\begin{figure*}[tp]
\centering
\includegraphics[width=\textwidth]{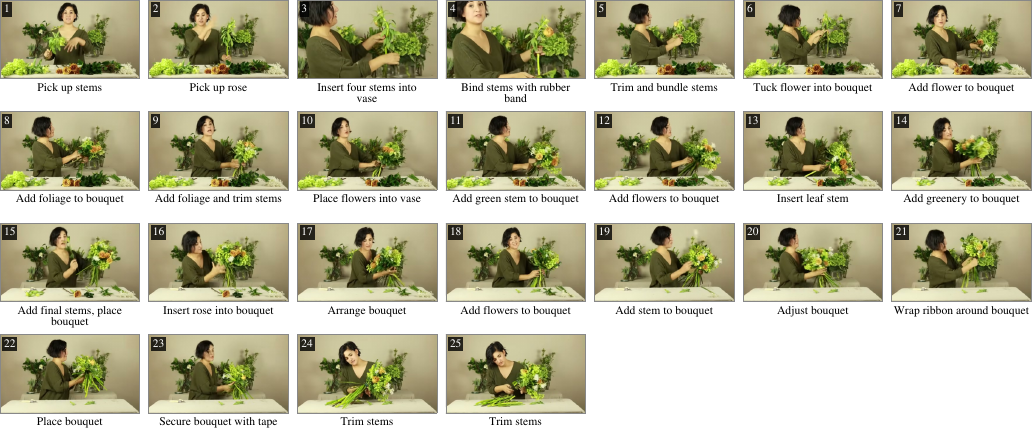}
\caption{\textbf{Training sequence: Make a Mixed Flowers Bouquet} (Hobbies and Crafts), shown as in Fig.~\ref{fig:supp_seq_frittata}.}
\label{fig:supp_seq_bouquet}
\end{figure*}

\begin{figure*}[tp]
\centering
\includegraphics[width=\textwidth]{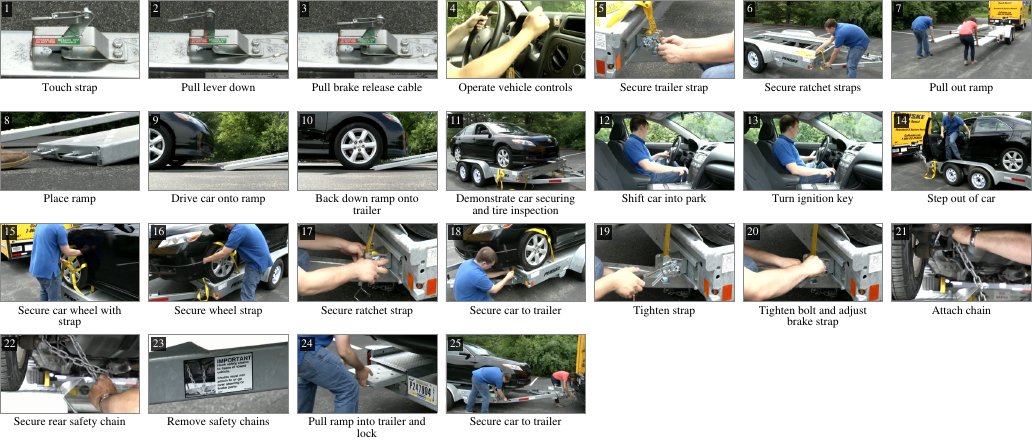}
\caption{\textbf{Training sequence: Hook Up a Tow Dolly and Lights to a Car} (Cars \& Other Vehicles), shown as in Fig.~\ref{fig:supp_seq_frittata}.}
\label{fig:supp_seq_towdolly}
\end{figure*}

\begin{figure*}[tp]
\centering
\includegraphics[width=\textwidth]{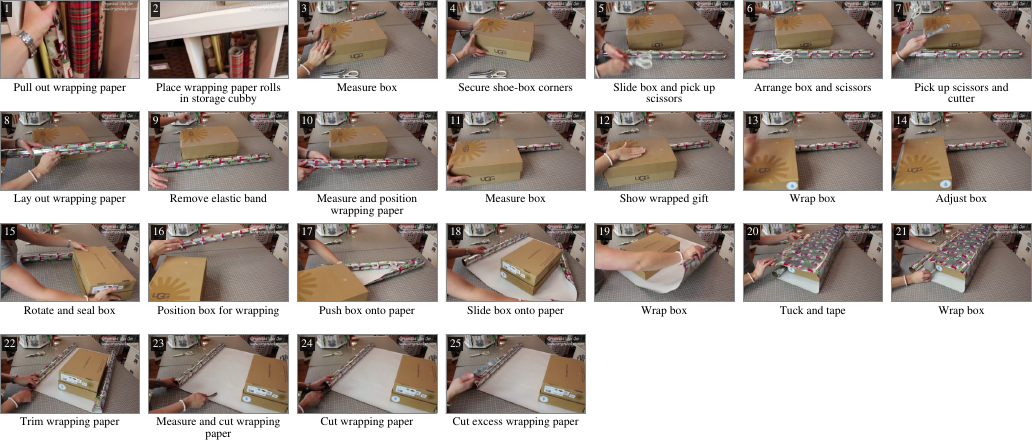}
\caption{\textbf{Training sequence: Wrap Large Presents} (Holidays and Traditions), shown as in Fig.~\ref{fig:supp_seq_frittata}.}
\label{fig:supp_seq_gift}
\end{figure*}

Figs.~\ref{fig:supp_seq_frittata}--\ref{fig:supp_seq_gift} show five 25-clip training sequences from different categories, each clip with its brief caption (language action).

\subsection{\ourevaldataset}
\label{sec:supp_qual_prose}
\label{sec:supp_bench_examples}
\begin{figure*}[tp]
\centering
\includegraphics[width=\textwidth]{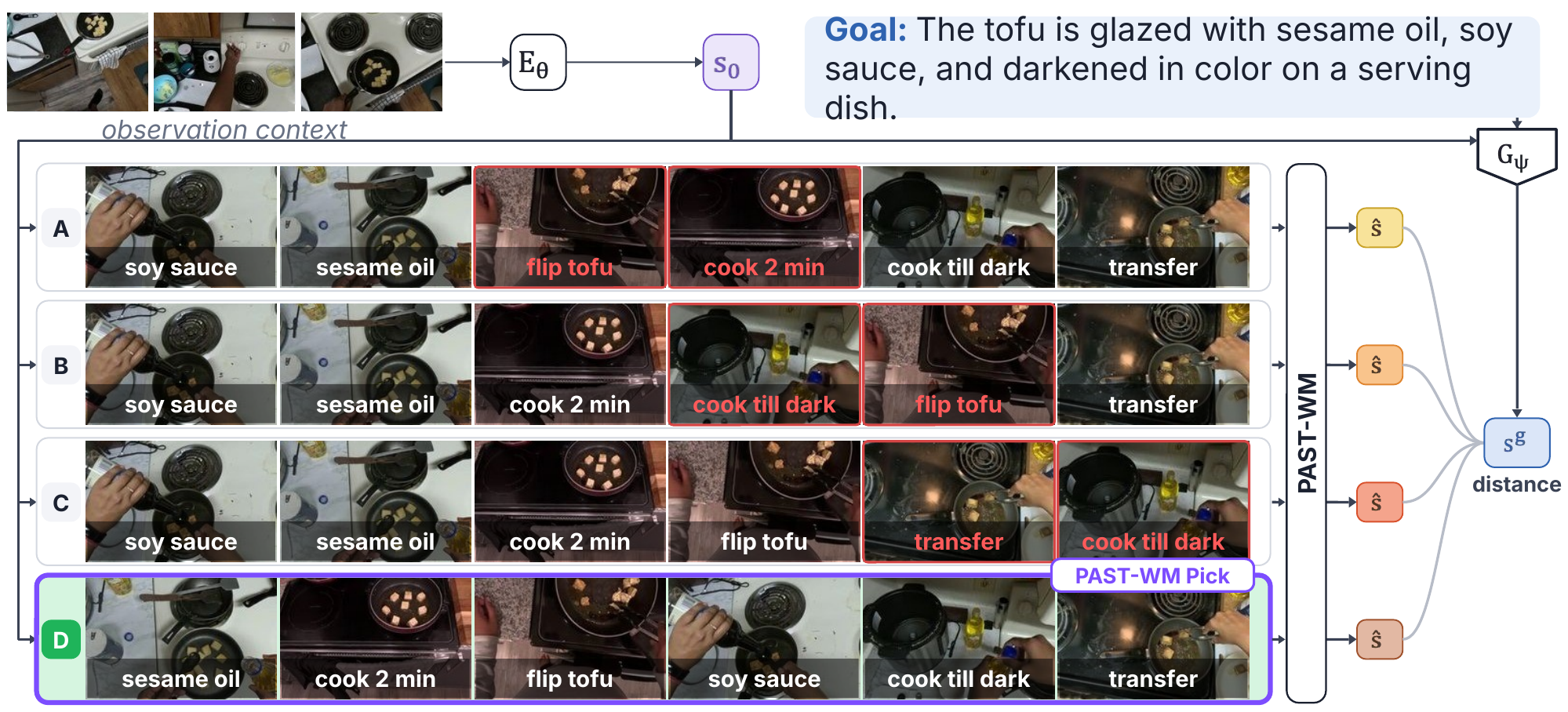}
\caption{\textbf{\ourevaldataset: Pan-fried tofu.} Correct: D, picked by \ourmethod.}
\label{fig:supp_cc4d_00455}
\end{figure*}

\begin{figure*}[tp]
\centering
\includegraphics[width=\textwidth]{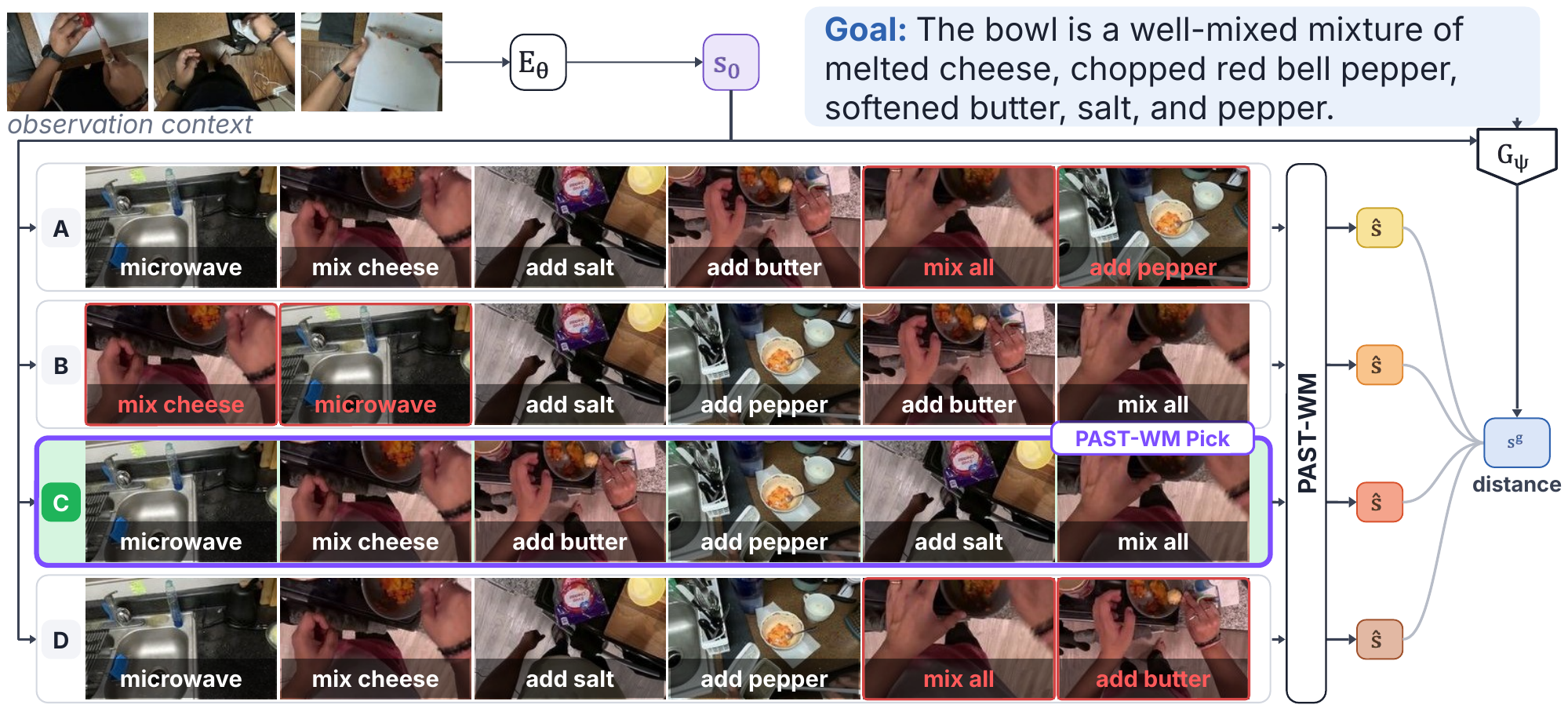}
\caption{\textbf{\ourevaldataset: Cheese pimiento.} Correct: C, picked by \ourmethod.}
\label{fig:supp_cc4d_00469}
\end{figure*}

\begin{figure*}[tp]
\centering
\includegraphics[width=\textwidth]{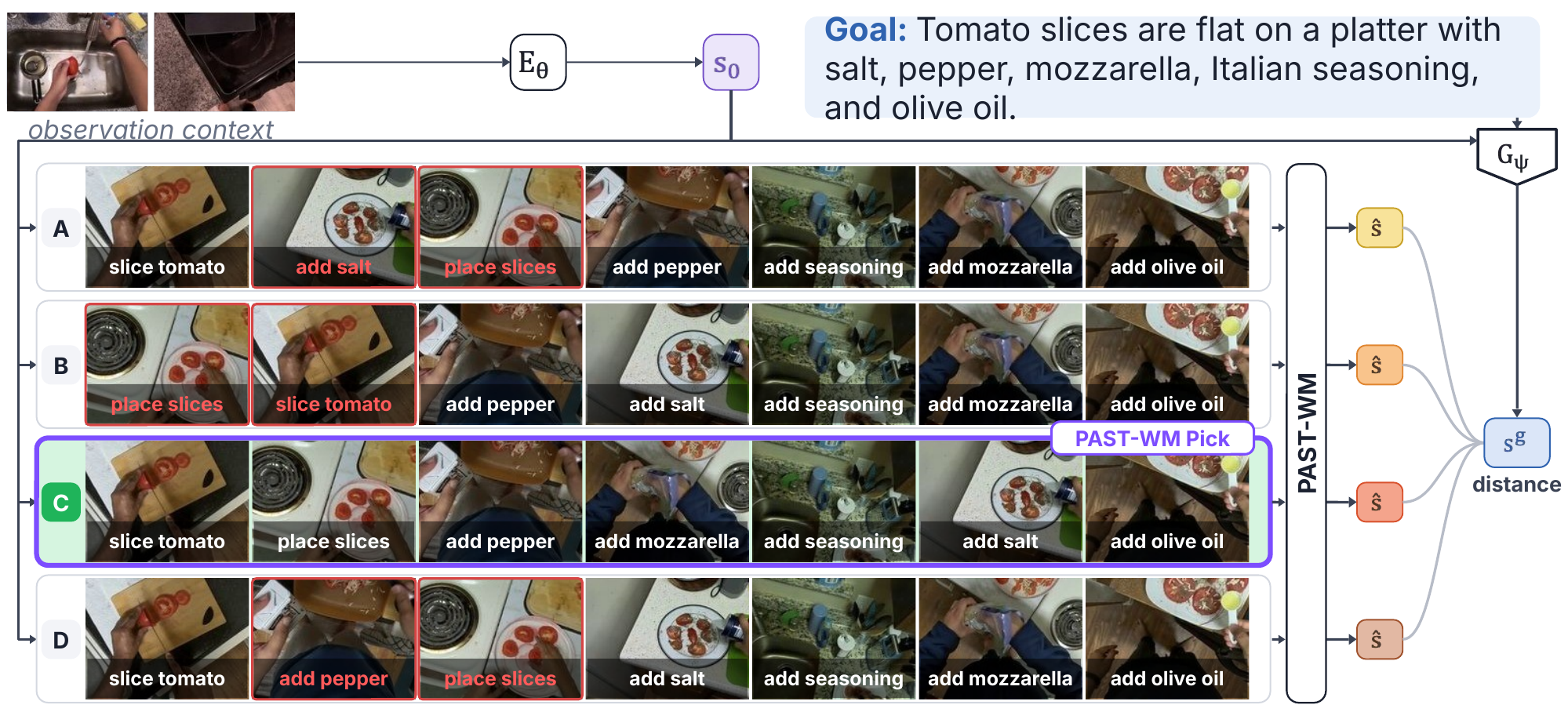}
\caption{\textbf{\ourevaldataset: Tomato mozzarella salad.} Correct: C, picked by \ourmethod.}
\label{fig:supp_cc4d_00022}
\end{figure*}

\begin{figure*}[tp]
\centering
\includegraphics[width=\textwidth]{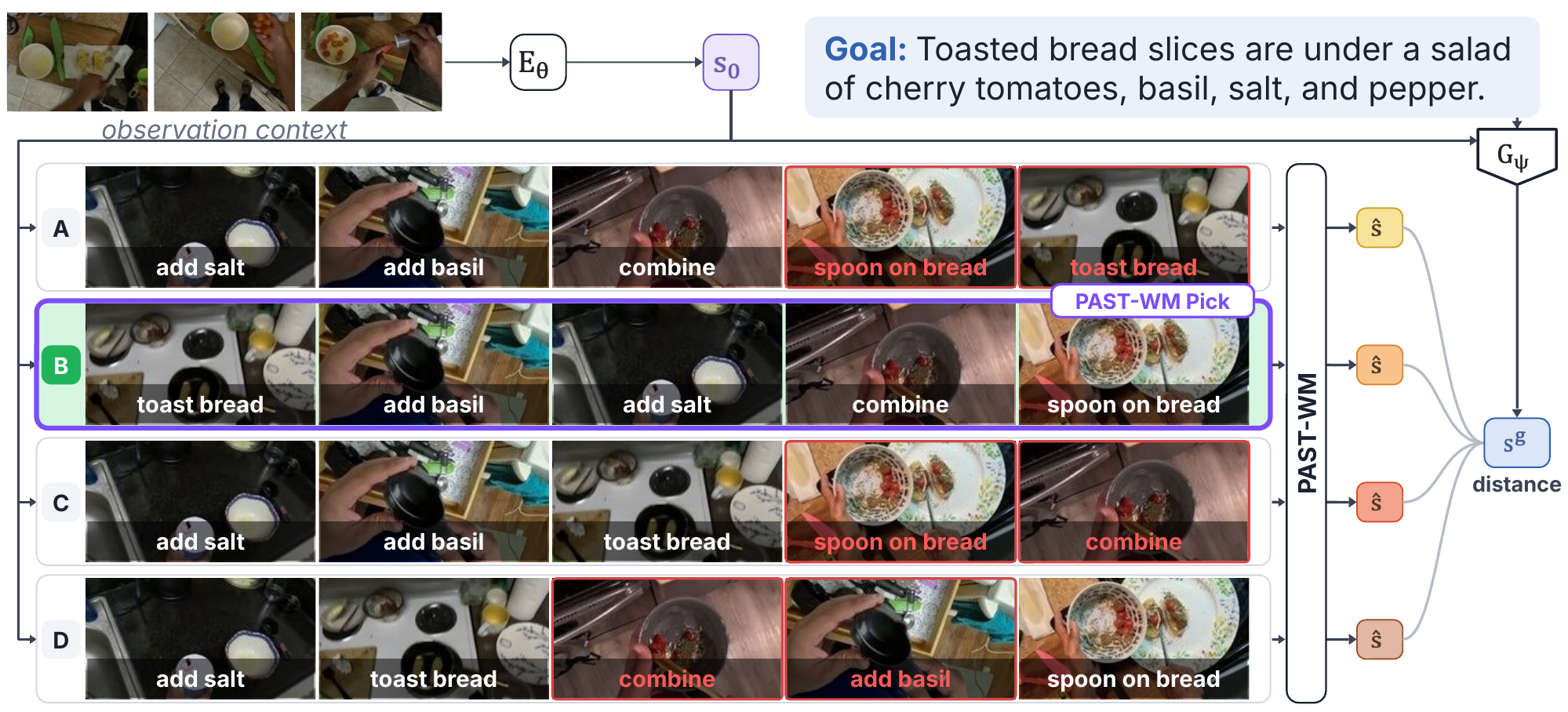}
\caption{\textbf{\ourevaldataset: Caprese bruschetta.} Correct: B, picked by \ourmethod.}
\label{fig:supp_cc4d_00226}
\end{figure*}

\begin{figure*}[tp]
\centering
\includegraphics[width=\textwidth]{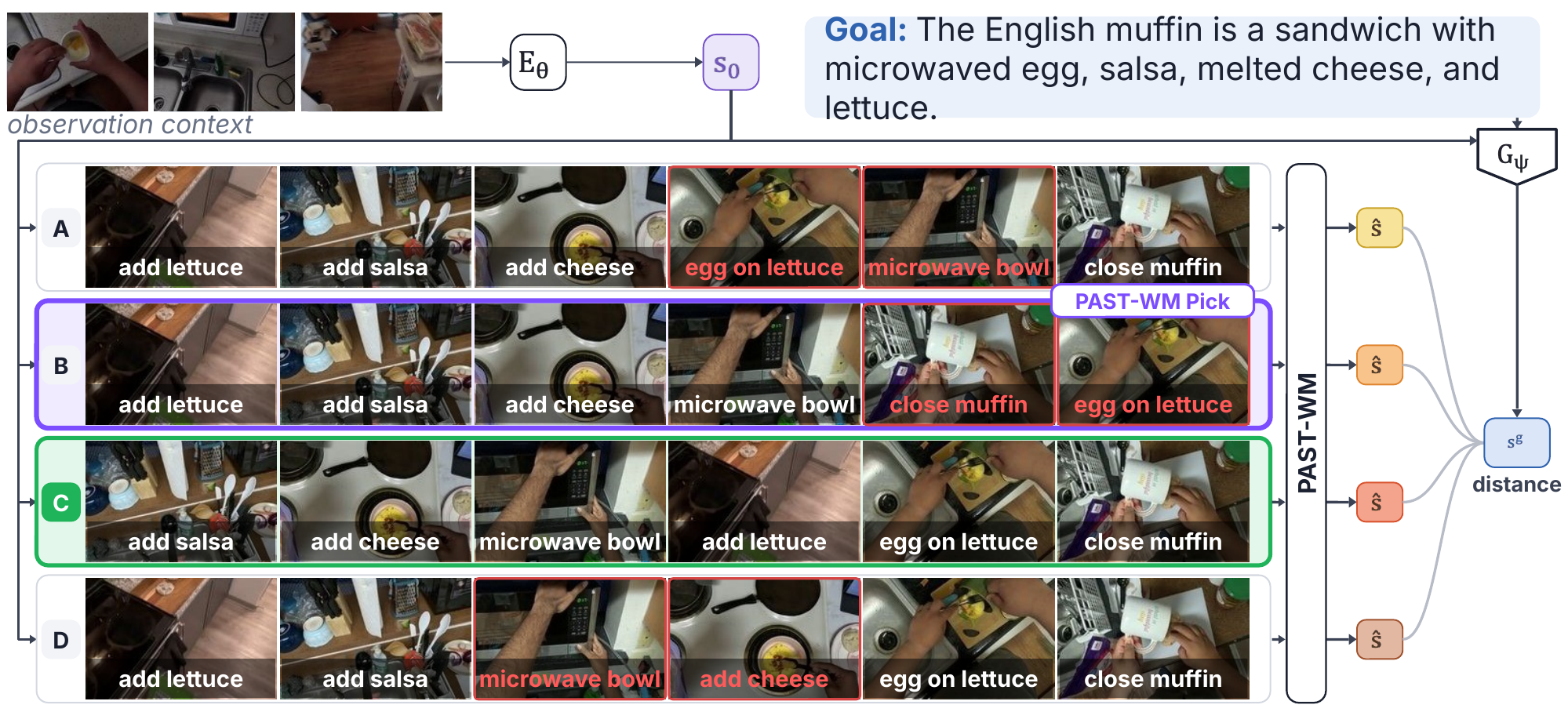}
\caption{\textbf{\ourevaldatasetspace failure case: Microwave egg sandwich.} Correct: C; \ourmethodspace picks B, which puts the muffin top on before the egg.}
\label{fig:supp_cc4d_00110}
\end{figure*}

Figs.~\ref{fig:supp_cc4d_00455}--\ref{fig:supp_cc4d_00226} show test questions that \ourmethodspace answers correctly and Fig.~\ref{fig:supp_cc4d_00110} one it misses. Top: the causal state encoder $E_\theta$ encodes the observation context into the start state $s_0$, and the goal predictor $G_\psi$ maps $s_0$ and the language goal to the goal state $s^g$. Bottom: the four candidate plans order the same donor clips differently (one frame per clip, with its ground-truth step name, shown for reading only; \ourmethodspace is not given it). \ourmethodspace rolls each plan out from $s_0$ to $\hat{s}$ and picks the one with the lowest distance to $s^g$; the correct plan is green, \ourmethod's pick is purple, and each wrong plan marks in red the two steps of the prerequisite it breaks.

\subsection{WP-PP}
\label{sec:supp_qual_pp}
\begin{figure*}[tp]
\centering
\includegraphics[width=\textwidth]{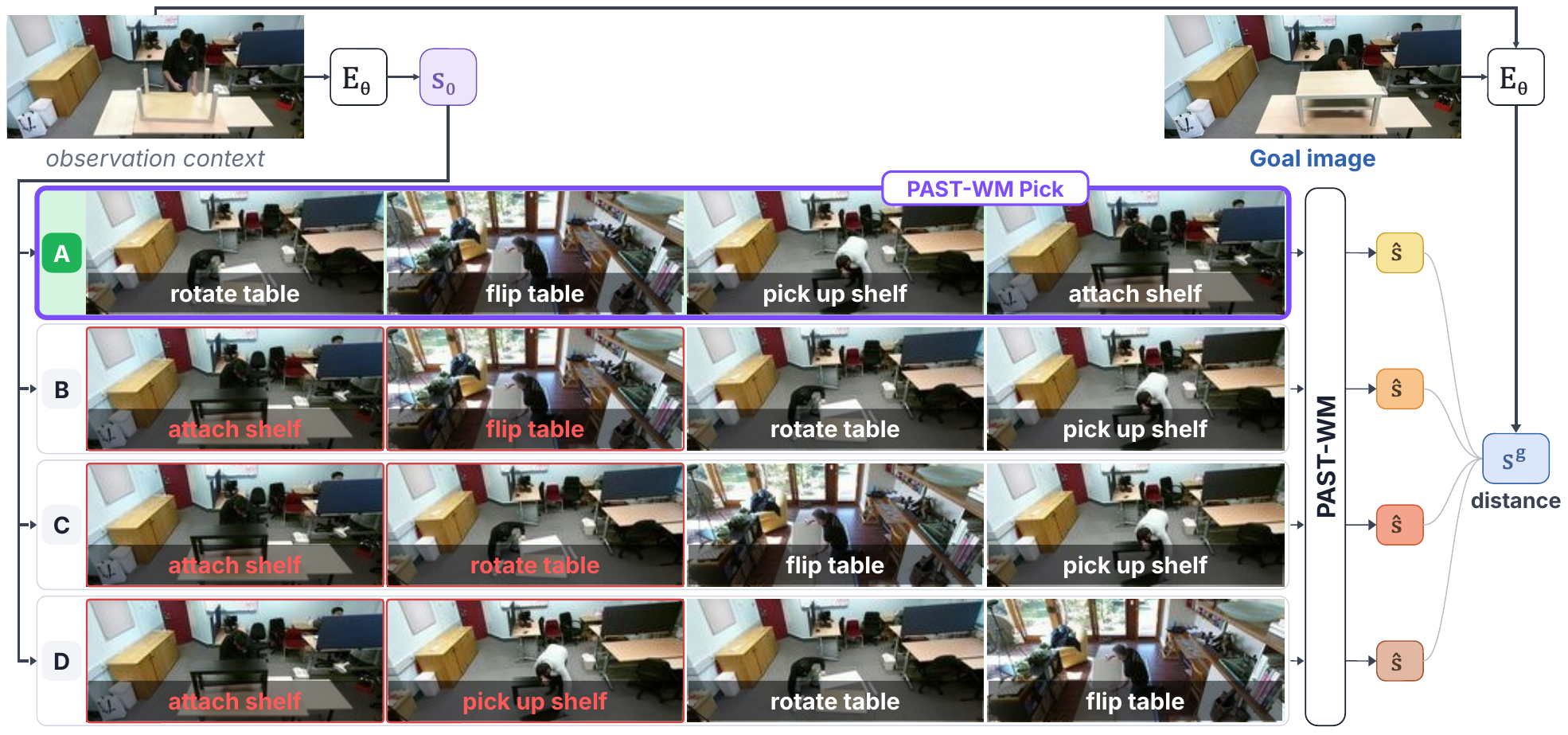}
\caption{\textbf{WP-PP: Assemble a table} (IKEA-ASM). Correct: A, picked by \ourmethod.}
\label{fig:supp_wp_01}
\end{figure*}

\begin{figure*}[tp]
\centering
\includegraphics[width=\textwidth]{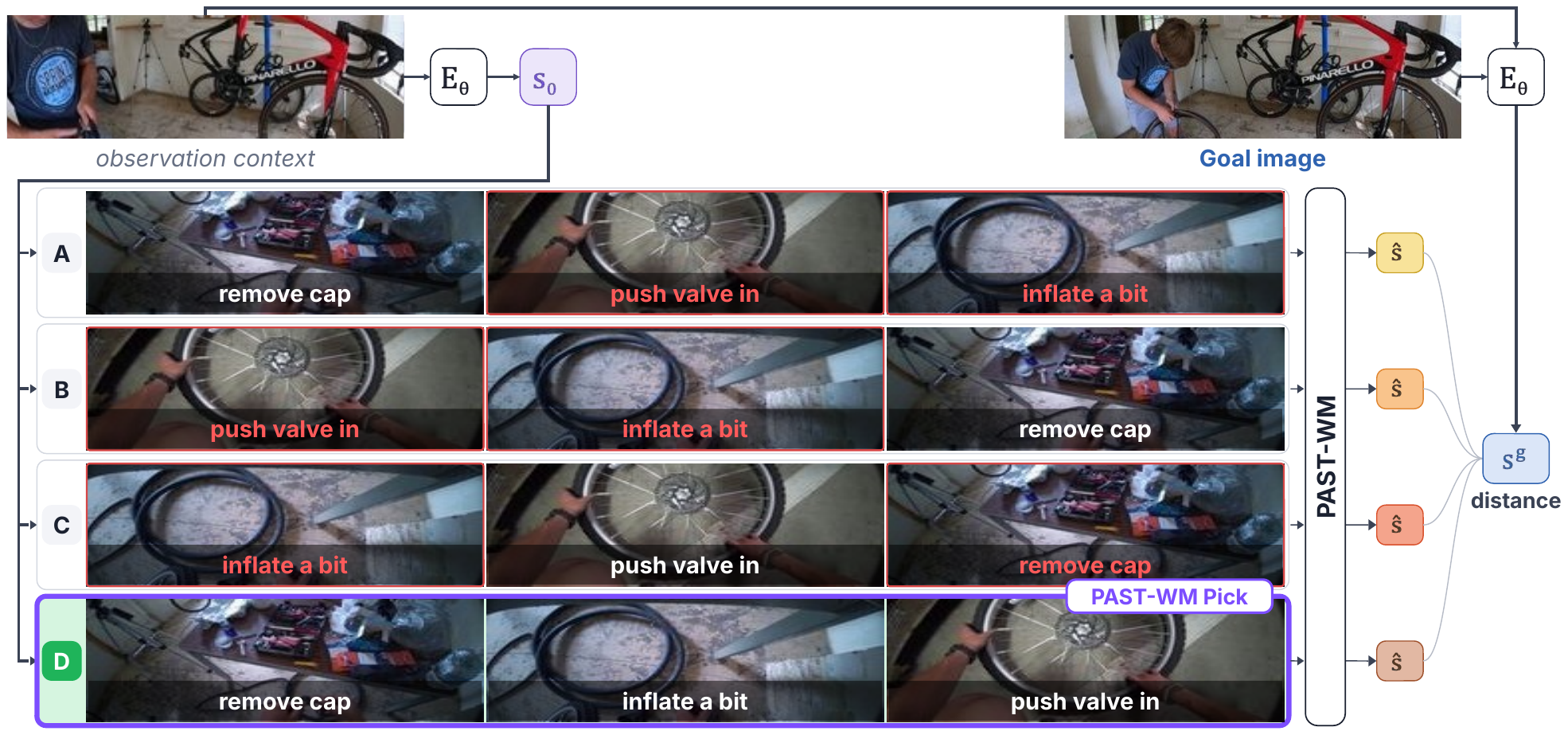}
\caption{\textbf{WP-PP: Fit a bike inner tube} (Ego-Exo4D). Correct: D, picked by \ourmethod.}
\label{fig:supp_wp_02}
\end{figure*}

\begin{figure*}[tp]
\centering
\includegraphics[width=\textwidth]{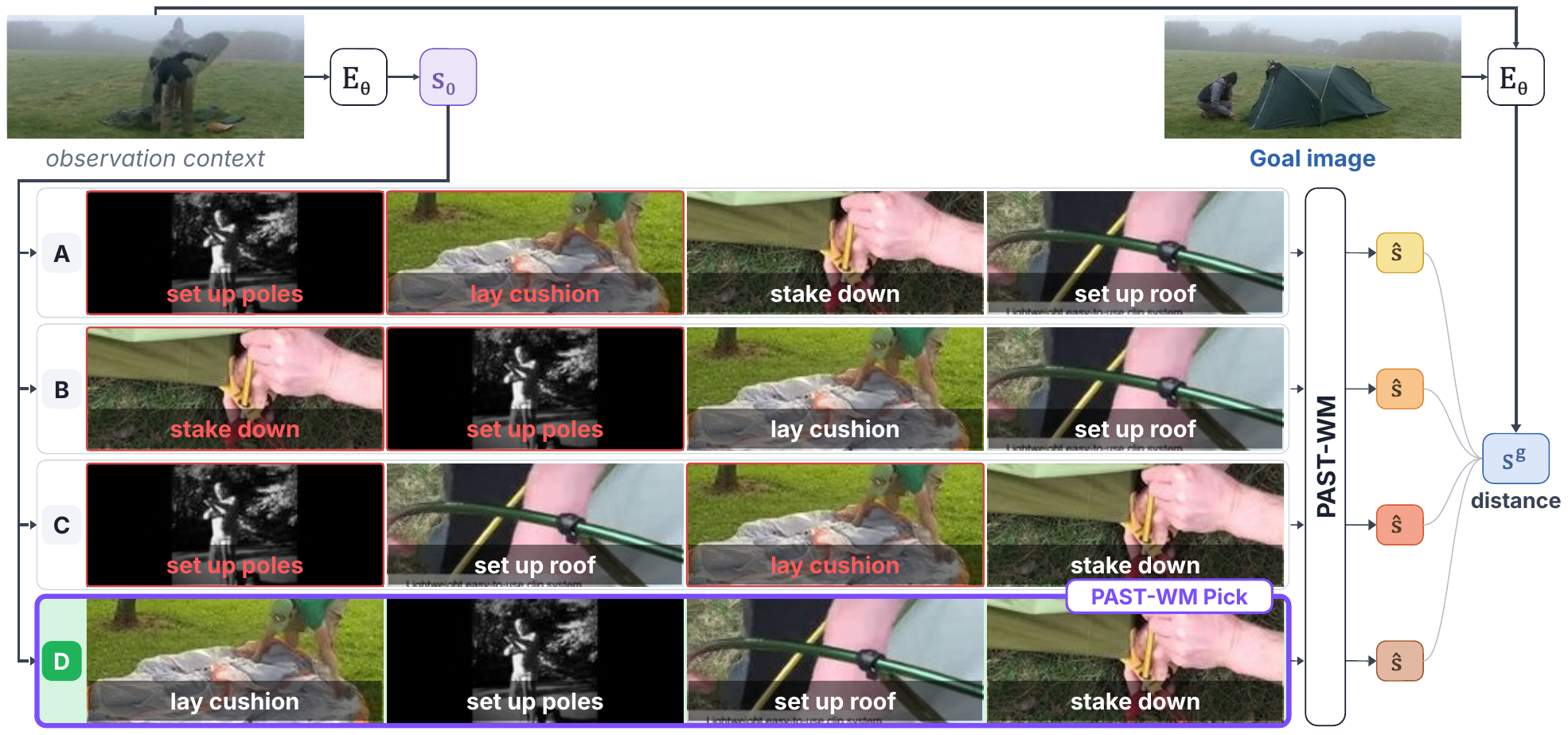}
\caption{\textbf{WP-PP: Pitch a tent} (COIN). Correct: D, picked by \ourmethod.}
\label{fig:supp_wp_07}
\end{figure*}

\begin{figure*}[tp]
\centering
\includegraphics[width=\textwidth]{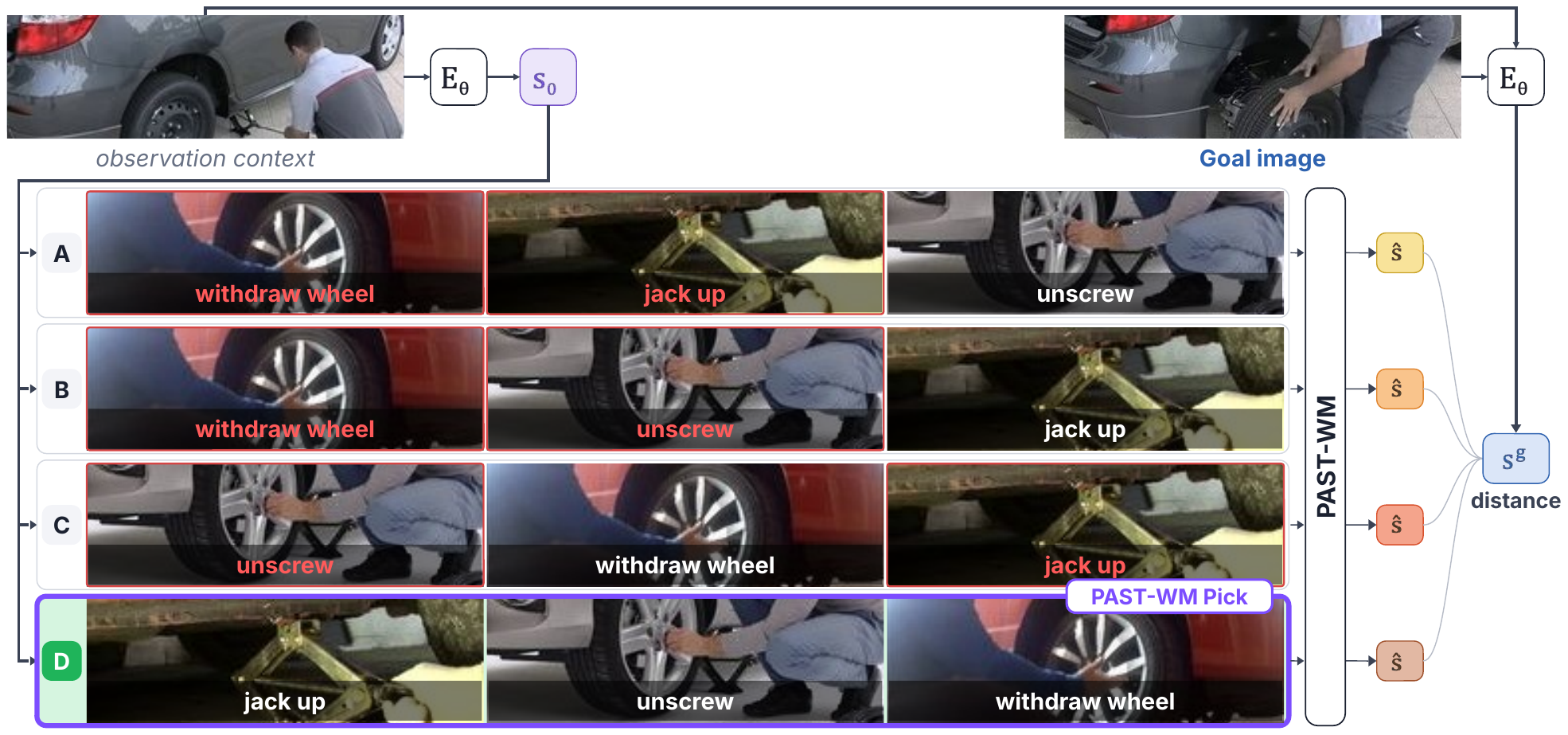}
\caption{\textbf{WP-PP: Change a tire} (CrossTask). Correct: D, picked by \ourmethod.}
\label{fig:supp_wp_00}
\end{figure*}

\begin{figure*}[tp]
\centering
\includegraphics[width=\textwidth]{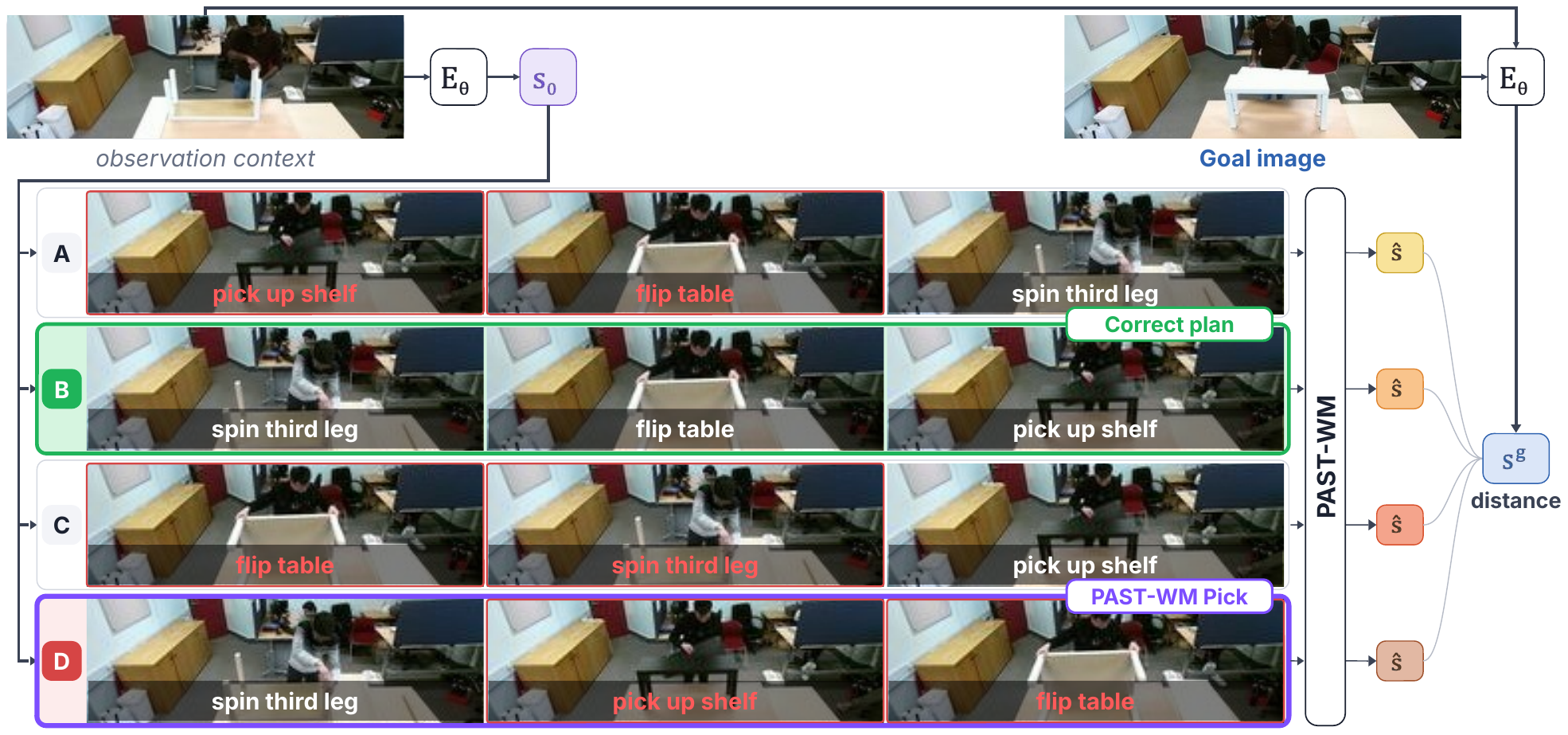}
\caption{\textbf{WP-PP failure case: Flip the table} (IKEA-ASM). Correct: B; \ourmethodspace picks D, which picks up the shelf before flipping the table.}
\label{fig:supp_wp_09}
\end{figure*}

Figs.~\ref{fig:supp_wp_01}--\ref{fig:supp_wp_00} show WP-PP questions that \ourmethodspace answers correctly and Fig.~\ref{fig:supp_wp_09} one it misses. Top: the causal state encoder $E_\theta$ encodes the observation context into the start state $s_0$ and, reading the goal image after it, into the goal state $s^g$. Bottom: the four candidate plans order the same action clips differently (one frame per clip, with its ground-truth action, again for reading only). \ourmethodspace rolls each plan out from $s_0$ to $\hat{s}$ and picks the one with the lowest distance to $s^g$; the correct plan is green, \ourmethod's pick is purple, and each wrong plan marks in red the first pair of actions it puts out of order.

\subsection{Online Mistake Detection}
\label{sec:supp_qual_omd}
\begin{figure*}[tp]
\centering
\includegraphics[width=\textwidth]{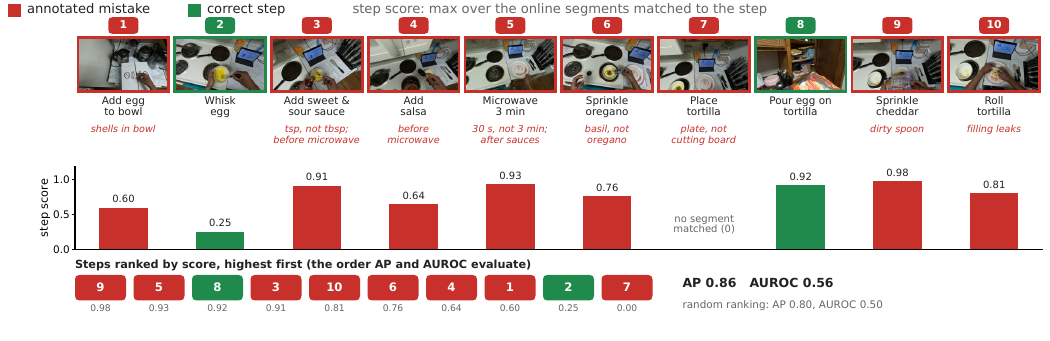}
\caption{\textbf{Online mistake detection: CaptainCook4D} (breakfast burritos). Top: middle frames of the annotated steps (red: mistake, with the annotated error below; green: correct). Middle: \ourmethod's step score, the maximum over the online segments matched to the step (seed 0). Bottom: the steps ranked by score, with the recording's AP and AUROC and those of a random ranking. The correct whisking step ranks below every scored mistake, but pouring the egg onto the tortilla, also correct, ranks third; placing the tortilla is matched to no segment and so ranks last.}
\label{fig:supp_omd_cc4d}
\end{figure*}

\begin{figure*}[tp]
\centering
\includegraphics[width=\textwidth]{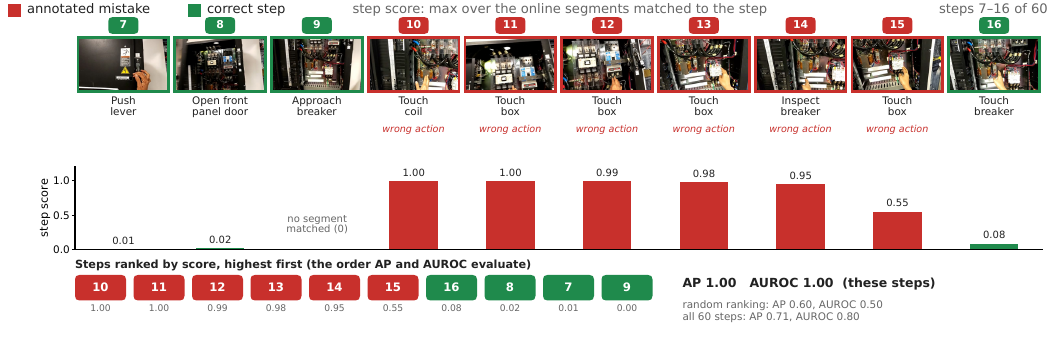}
\caption{\textbf{Online mistake detection: HoloAssist} (changing a circuit breaker; steps 7--16 of 60), shown as in Fig.~\ref{fig:supp_omd_cc4d}. The six wrong actions (touching the coil and the breaker box, and inspecting the breaker) all rank above the correct steps around them.}
\label{fig:supp_omd_holo}
\end{figure*}

\begin{figure*}[tp]
\centering
\includegraphics[width=\textwidth]{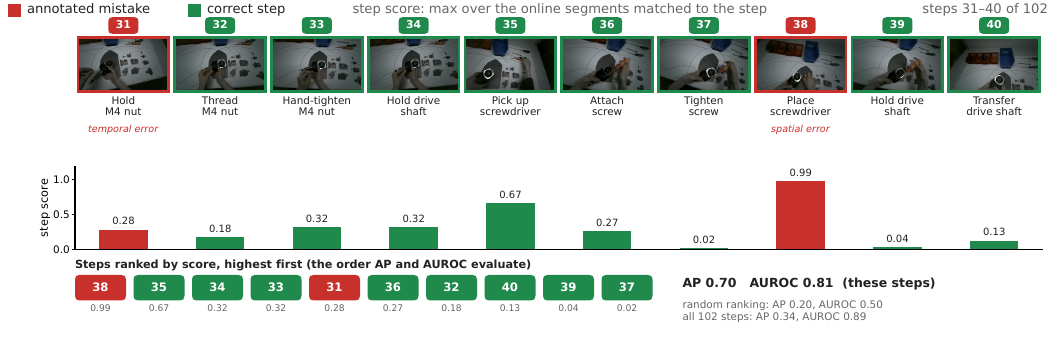}
\caption{\textbf{Online mistake detection: IMPACT-ego} (reassembly; steps 31--40 of 102), shown as in Fig.~\ref{fig:supp_omd_cc4d}. The spatial error when placing the screwdriver ranks first, while the temporal error when holding the M4 nut ranks below three correct steps.}
\label{fig:supp_omd_impact}
\end{figure*}

\begin{figure*}[tp]
\centering
\includegraphics[width=\textwidth]{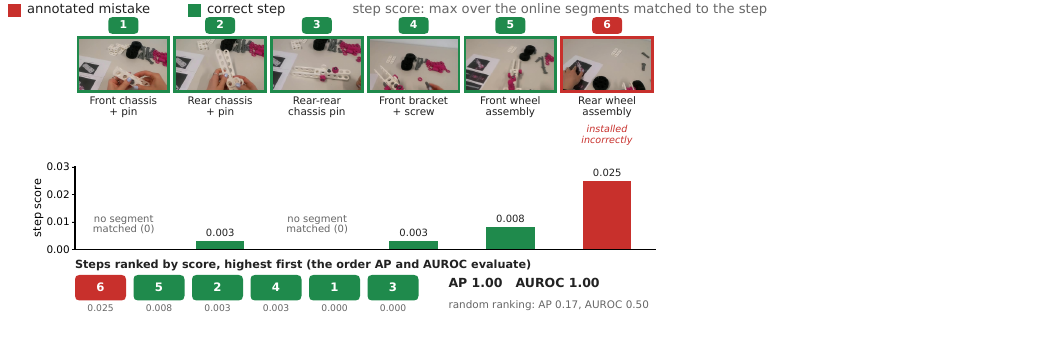}
\caption{\textbf{Online mistake detection: IndustReal} (assembling the toy car), shown as in Fig.~\ref{fig:supp_omd_cc4d}. The incorrectly installed rear wheel ranks first.}
\label{fig:supp_omd_ir}
\end{figure*}

Figs.~\ref{fig:supp_omd_cc4d}--\ref{fig:supp_omd_ir} show \ourmethod's step scores for one recording per dataset, as the evaluation computes them (Sec.~\ref{sec:supp_omd_setup}). Top: the middle frame of each annotated step (red: mistake, with the annotated error below; green: correct). Middle: the step's score, the maximum mistake score over the online segments assigned to it (each segment goes to the annotated step whose end is nearest to its own; 0 if none). Bottom: the steps ranked by score; AP and AUROC evaluate this ranking with no threshold, and we list a random ranking's values for reference. HoloAssist and IMPACT-ego recordings have 34--102 steps, so we show ten consecutive steps and give AP and AUROC both for these steps and for the whole recording. See the \href{https://vision.cs.utexas.edu/projects/PAST-WM/}{project page} for more visualizations.

\clearpage

\clearpage

\clearpage

\clearpage
\begin{figure*}[t]
\centering
\fbox{\parbox{0.96\textwidth}{\footnotesize\setlength{\parindent}{0pt}
You annotate procedural videos for training a model of how actions change the physical world. You receive every action of one video, in chronological order, each with a short label, a detailed description and a segment summary. Decide which actions are real physical activity worth keeping and which are only presentation.\par
\par\smallskip
1. Goal. Write the single most specific goal that the actions of the video jointly pursue.\par
2. Read the whole sequence before labelling. An action that prepares, fetches, positions or waits for a later step is relevant.\par
3. For each action decide physical\_change: true if hands, tools or the body change the state of objects or the scene (moving, opening, cutting, attaching, pouring, assembling, cleaning, wrapping, placing, adjusting, putting on clothing, feeding or handling an animal, ...). False if nothing in the world changes: talking, gesturing, pointing, posing, looking, holding something up only to show it, title cards, static shots.\par
\hspace*{1em}Also true when objects change state by themselves during the action, without hands: drying, cooking, baking, boiling, melting, cooling, setting, rising, fermenting, charging (waiting steps).\par
\hspace*{1em}An action that mixes talking or showing with a real manipulation has physical\_change true.\par
\par\smallskip
Categories:\par
- ESSENTIAL: directly advances the goal.\par
- SUPPORTING: enables a later action (fetching, setup, positioning, waiting, cleanup). List the later action ids in supports\_actions.\par
- INCIDENTAL: does not advance the goal.\par
- REDUNDANT: repeats something already done with no further progress. Repeated manipulations that accumulate progress (several coats, many cuts, stirring) are not redundant.\par
- UNCERTAIN: not enough evidence.\par
\par\smallskip
reason (required for every action):\par
- ``none'' for ESSENTIAL, SUPPORTING and UNCERTAIN.\par
- For INCIDENTAL or REDUNDANT, the one that fits best: ``talking\_to\_camera'', ``presenting\_object'' (holding up, displaying or showing something without using it), ``posing'', ``title\_or\_static\_shot'', ``redundant\_repeat'', or ``off\_goal\_physical'' (a real manipulation that is unrelated to the goal).\par
\par\smallskip
Rules:\par
- Judge by what physically happens, not by word overlap with the goal.\par
- When unsure whether something physically changed, set physical\_change true.\par
- explanation: ``'' for ESSENTIAL, SUPPORTING and UNCERTAIN; otherwise one short sentence (at most 20 words) grounded in the descriptions.\par
- Return exactly one entry per action id listed under ACTIONS TO LABEL, in the given order, and nothing for context-only actions.\par
- Output only the JSON object.\par
}}
\caption{Physical-action filter prompt. The user message lists each clip's id, times, captions and segment summary.}
\label{fig:supp_filter_prompt}
\end{figure*}

\begin{figure*}[t]
\centering
\fbox{\parbox{0.96\textwidth}{\scriptsize\setlength{\parindent}{0pt}
You are given a previous language state and recent clip summaries from the same procedural video.\par
\par\smallskip
Your task is to write a cumulative summary of how far the task has progressed after all clips seen so far, ending with the latest clip.\par
\par\smallskip
Task progress is the most important thing to convey. Lead with the stage the work has reached, then add only the physical configuration that matters for that stage.\par
\par\smallskip
This summary is read as a goal description: a model looking at an earlier point in the video must be able to read it and understand what stage the work has reached. Write what the scene amounts to, not a list of what is in it. Two clips at different stages of the task must not produce the same summary.\par
\par\smallskip
The previous language state is your memory of everything that came before the recent clips. Carry its content forward, but revise or remove facts if the recent clip summaries contradict them.\par
\par\smallskip
The recent clip summaries are ordered from oldest to newest. The latest clip summary is the strongest evidence for the current state.\par
\par\smallskip
Compress by generalisation, never by omission. Nothing that happened should be dropped; it should be described more coarsely:\par
\hspace*{0.8em}\textbullet\ Group similar objects into a single category rather than listing them individually. Prefer ``assorted small toys and candy'' over naming each item.\par
\hspace*{0.8em}\textbullet\ Describe the overall configuration and how far the task has progressed, rather than itemising objects, attributes and locations one at a time.\par
\hspace*{0.8em}\textbullet\ When detail and length conflict, always choose the coarser grouping. A shorter, more general sentence is better than a longer, more specific one.\par
\hspace*{0.8em}\textbullet\ Drop information that has been superseded. When a state change makes an earlier detail no longer true, remove that detail rather than keeping both descriptions. If separate ingredients have been combined, describe the mixture, not the separate ingredients. If a part has been installed, describe it in place, not also as a loose item. If a container has been emptied into something else, describe where the contents are now.\par
\hspace*{0.8em}\textbullet\ Drop decorative or static scene-setting. Background arrangements, display pieces, intro props and fixed surroundings that never change and are never used do not belong in the summary. Keep a background element only if it is used in the task, is acted on, or changes during the video.\par
\hspace*{0.8em}\textbullet\ Do not summarize the actions or retell the procedure step by step. Describe what is true now.\par
\par\smallskip
Focus only on persistent physical state: which objects or materials are present (grouped into categories), what has been assembled, filled, opened, cleaned, cooked, or otherwise transformed, and how far the work has progressed.\par
\par\smallskip
Ignore:\par
\hspace*{0.8em}\textbullet\ temporary hand or body movements;\par
\hspace*{0.8em}\textbullet\ camera motion or viewpoint changes;\par
\hspace*{0.8em}\textbullet\ repeated information;\par
\hspace*{0.8em}\textbullet\ minor visual details;\par
\hspace*{0.8em}\textbullet\ actions that do not affect the persistent state;\par
\hspace*{0.8em}\textbullet\ spoken narration, subtitles, on-screen instructional text, or conversational content unless it directly identifies a visible object or persistent physical state;\par
\hspace*{0.8em}\textbullet\ gestures, pointing, looking, posing, or other body movements unless they reveal a relevant persistent physical relationship involving an object;\par
\hspace*{0.8em}\textbullet\ logo animations, title cards, intro or outtake screens, slide decks, diagrams, watermarks, captions, and overlay text unless they directly identify a persistent physical object or state;\par
\hspace*{0.8em}\textbullet\ camera or framing descriptions such as close-up, shot, view, frame, foreground, background, visible, or shown;\par
\hspace*{0.8em}\textbullet\ human identity, appearance, clothing, nails, facial expressions, poses, singing, speaking, looking, pointing, and gesturing unless they establish a persistent physical state involving an object;\par
\hspace*{0.8em}\textbullet\ decorative background objects, room-tour details, pets, bystanders, scenery, and vehicle or camera movement unless they are the main object of the procedure or undergo a persistent state change;\par
\hspace*{0.8em}\textbullet\ unsupported details.\par
\par\smallskip
Do not treat what a person says as part of the world state. Do not describe that a person is speaking, explaining, looking, pointing, or gesturing unless the relevant persistent object state or object relationship is itself visible or clearly supported. For example, do not write ``the person is looking at the pot,'' but you may write ``the pot is on the counter'' if that object/location is visible or clearly supported.\par
\par\smallskip
Do not invent unsupported details. If a fact is unclear, omit it rather than guessing.\par
\par\smallskip
Previous language state:\par
\{previous\_language\_state\}\par
\par\smallskip
Recent clip summaries:\par
1. \{clip\_summary\_1\}\par
2. \{clip\_summary\_2\}\par
3. \{clip\_summary\_3\}\par
...\par
N. \{clip\_summary\_N\}\par
\par\smallskip
Return exactly the following format:\par
\par\smallskip
State: \textless{}at most 45 words, one or two sentences, summarising the cumulative world state after the latest clip\textgreater{}\par
\par\smallskip
Key persistent facts:\par
\hspace*{0.8em}\textbullet\ \textless{}short persistent fact\textgreater{}\par
\hspace*{0.8em}\textbullet\ \textless{}short persistent fact\textgreater{}\par
\hspace*{0.8em}\textbullet\ \textless{}short persistent fact\textgreater{}\par
\par\smallskip
Requirements:\par
\hspace*{0.8em}\textbullet\ The State line must be at most 45 words in total. This is a hard limit. One or two sentences are both fine; use a second sentence if it makes the summary clearer than cramming everything into one.\par
\hspace*{0.8em}\textbullet\ The State line must describe the current state, not the action that produced it.\par
\hspace*{0.8em}\textbullet\ The State line must make the stage of the task clear. If the objects have not moved but the work has advanced, say how it has advanced.\par
\hspace*{0.8em}\textbullet\ Prefer categories over enumerations in the State line. If you find yourself joining more than three items with commas, group them into a category instead.\par
\hspace*{0.8em}\textbullet\ The key persistent facts are private memory passed to the next clip, not part of the answer being collected. Use them to carry forward specifics that do not fit inside the State line.\par
\hspace*{0.8em}\textbullet\ Include at most three key persistent facts.\par
\hspace*{0.8em}\textbullet\ Keep each persistent fact to one short sentence or phrase.\par
\hspace*{0.8em}\textbullet\ Do not list the full sequence of actions.\par
\hspace*{0.8em}\textbullet\ Do not include explanations, reasoning, confidence scores, or additional text.\par
}}
\caption{Language-state prompt. \{previous\_language\_state\} is the previous clip's state and facts (``None. This is the first clip in the sequence.'' at the start); the summaries are those of the previous and current clip.}
\label{fig:supp_state_prompt}
\end{figure*}

\end{document}